\documentclass[sigconf]{acmart}

\AtBeginDocument{%
  }

\acmConference[KDD '27]{Conference on Knowledge Discovery and Data Mining}{August, 2027}{San Jose, CA, USA}
\setcopyright{none}
\renewcommand\footnotetextcopyrightpermission[1]{} % removes first-page permission block
\usepackage{algorithm}
\usepackage{algpseudocode}
\usepackage{amsmath,amsfonts,amsthm,bm}
\usepackage{tcolorbox}
\usepackage{caption}
\usepackage{graphicx}
\usepackage{mathtools}
\usepackage{multirow, multicol}
\usepackage{tabularx, booktabs}
\usepackage{ragged2e} % For better text wrapping
\newcolumntype{Y}{>{\RaggedRight\arraybackslash}X} % Custom wrapping column
\newcolumntype{C}{>{\centering\arraybackslash}X}
\usepackage{threeparttable}
\usepackage{enumitem}
\usepackage{makecell}
\newcommand{\val}[2]{#1{\scriptsize\,$\pm$#2}}
\newcommand{\best}[2]{\textbf{#1{\scriptsize\,$\pm$#2}}}
\newcommand{\second}[2]{\underline{#1{\scriptsize\,$\pm$#2}}}
\newcommand{\rlab}[1]{\rotatebox[origin=c]{90}{\emph{#1}}}
\newcommand{\ind}{\mathbf{1}}
\newcommand{\G}{\mathcal{G}}
\newcommand{\E}{\mathbb{E}}
\newcommand{\Var}{\operatorname{Var}}
\newcommand{\Cov}{\operatorname{Cov}}
\newcommand{\Ber}{\mathrm{Bernoulli}}

\newcommand{\Nbin}{N_{\mathrm{bin}}}
\newcommand{\Svl}{S^{(t)}_{v,\ell}}
\newcommand{\Cvl}{C^{\omega}_{v,\ell}}
\newcommand{\mvl}{\mu_{v,\ell}}
\newcommand{\svl}{\sigma^{2}_{v,\ell}}
\newcommand{\ewl}{\textsc{E-WL}}
\newcommand{\muwl}{\ensuremath{\mu}\textsc{-WL}}
\begin{document}

% TODO(title): final title TBD. Alternatives:
%   (A) ugraph2vec: Closed-Form Inductive Embeddings for Uncertain Graphs
%   (B) ugraph2vec: Training-Free Whole-Graph Embeddings for Uncertain Graphs
% \title{Sketch-EWL: Closed-Form, Sampling-Free Uncertain Graph Embeddings}
% \title{Sketch-EWL: Embedding Uncertain Graphs in Expectation}
\title{E-WL: Sampling-Free Uncertain Graph Embeddings}
% \title{Expected Weisfeiler–Lehman on Uncertain Graphs}

\author{Nikolaos Andriotis}
\orcid{0000-0002-2212-1319}
\affiliation{%
  \department{School of Electrical and Computer Engineering}
  \institution{National Technical University of Athens}
  \city{Athens}
  \country{Greece}}
\email{nandriotis@mail.ntua.gr}

\author{Dimitrios Tsoumakos}
\orcid{0000-0003-4420-8949}   % from his ORCID link on OpenReview
\affiliation{%
  \department{School of Electrical and Computer Engineering}
  \institution{National Technical University of Athens}
  \city{Athens}
  \country{Greece}}
\email{dtsouma@mail.ntua.gr}

\author{Arijit Khan}
\orcid{0000-0002-7312-6312}
\affiliation{%
  \department{Department of Computer Science}
  \institution{Bowling Green State University}
  \city{Bowling Green}
  \state{Ohio}
  \country{USA}}
%\affiliation{%
%  \department{Department of Computer Science}
%  \institution{Aalborg University}
%  \city{Aalborg}
%  \country{Denmark}}
\email{arijitk@bgsu.edu}
  
\author{Yllka Velaj}
\orcid{0009-0001-4019-6816}
\affiliation{%
  \department{Faculty of Computer Science \& ds:UniVie}
  \institution{University of Vienna}
  \city{Vienna}
  \country{Austria}}
%\affiliation{%
%  \department{ds:UniVie}
%  \institution{University of Vienna}
%  \city{Vienna}
%  \country{Austria}}
\email{yllka.velaj@univie.ac.at}

\renewcommand{\shortauthors}{Andriotis et al.}

\begin{abstract}
Edges in many real-world graphs carry existence probabilities, and
evaluating structural queries over such uncertain graphs is \#P-hard
under Possible World Semantics (PWS). We ask whether a single
fixed-length vector can serve as a whole-graph surrogate for learning
over uncertain graph collections, and present Sketch-EWL, a
closed-form, training-free, and inductive embedding that requires no possible-world
enumeration. Its core, Expected-WL (E-WL), augments the
Weisfeiler--Lehman test with the closed-form mean and variance of
neighbourhood label counts in linear time. We prove these are
the exact first two PWS moments of the label counts with node labels fixed across possible worlds, that the variance channel strictly
refines the mean-only scheme, and that topology-only embeddings are
provably blind to uncertainty. A deterministic count-sketch then
compresses the E-WL tokens into a fixed-length, training-free vector, whose guarantees carry end-to-end. Empirically,
Sketch-EWL attains $\mathrm{ARI}\,0.97$--$1.00$ on uncertainty-driven
clustering where Graph2Vec is at chance, runs three orders of magnitude faster than
sampling $100$ possible worlds while achieving nearly double the ARI, attains the highest mean accuracy on all four real-world brain-connectivity datasets (up to $84.8\%$ accuracy
and $0.941$ AUC) and, across 137 real graphs as large as 106M edges or 59M nodes, runs at a $1.72\times$ median slowdown over standard WL. The same E-WL features can further augment message-passing GNNs, yielding accuracy gains in some settings.
\end{abstract}

\maketitle
% \smallskip
\section{Introduction}
% \subsection{Motivation}
 
Graph-structured data arise from social, biological, traffic, and medical domains~\cite{MALKOV201461,Kuramochi,SimRank,Aggarwal2010,node2vec,graph2vec,deepwalk}. Because core graph operations, such as similarity, isomorphism testing, substructure matching, are NP-hard or worse, a dominant paradigm maps each graph to a fixed-length vector that preserves its structural properties~\cite{word2vec,deepwalk}, turning expensive pairwise comparisons into vector operations and enabling clustering, classification, retrieval, and sub-linear similarity search over large graph collections~\cite{MALKOV201461}. As such, an embedding, computed once, serves many downstream tasks without a bespoke algorithm per task. This paradigm breaks, however, when edges are \emph{uncertain}: An embedding that collapses an uncertain graph to a single deterministic representative discards the distributional information that its edge probabilities carry.

In the probabilistic data management literature, an uncertain graph $\mathcal{G}=(V,E,p)$~\cite{khan} is read under Possible World Semantics (PWS)~\cite{PWS} as a distribution over $2^{|E|}$ deterministic graphs, so any structural quantity (degree, connectivity, subgraph count) becomes a random variable over worlds~\cite{potamias2010knn,LiCFHM18,KKQ19,HGXTHCH19,KKHR20,SahaK0L23a,parchas}. Edge probabilities arise from noisy measurements~\cite{NOISE}, conflicting sources~\cite{uncertain_sources}, or confidence-scored observations, e.g., protein--protein interactions detected with some confidence~\cite{asthana}. Exact answers to even simple queries are \#P-hard~\cite{Ball1986,valiant1979complexity}, since network reliability subsumes most queries of interest.

\begin{table}[h!]
\centering
\caption{Positioning of Sketch-EWL relative to prior work.}
\label{tab:related_positioning}
\footnotesize
\setlength{\tabcolsep}{2pt}
\begin{tabular}{lcccc}
\toprule
\textbf{Method} & \textbf{Unsupervised} & \textbf{Whole-graph} & \textbf{Edge prob.}  & \textbf{Train-free} \\
\midrule
URGE~\cite{urge}          & \checkmark &            & \checkmark \\
UnG-MoCha~\cite{ung-mocha}&            & \checkmark & \checkmark \\
UKGE~\cite{ukge}          &            &            & \checkmark \\
Graph2Vec~\cite{graph2vec} & \checkmark & \checkmark &            \\
GIN~\cite{GIN}            &            & \checkmark &            \\
GINE~\cite{Hu*2020Strategies} &        & \checkmark &  \\
InfoGraph~\cite{infograph} & \checkmark & \checkmark &            \\
\midrule
Sketch-EWL (this work)          & \checkmark & \checkmark & \checkmark & \checkmark \\
\bottomrule
\end{tabular}
% \vspace{-2.em}
\end{table}
Existing approaches fall into three families, none yielding a reusable, probability-aware whole-graph vector, i.e., one vector per graph in a coordinate system shared by all graphs, so that
different graphs are directly comparable (Table~\ref{tab:related_positioning}). Probabilistic Query Evaluation (PQE)~\cite{dalvi2004,grohe2023bag,parchas,parchas2015uncertain} computes tractable closed-form surrogates for a \emph{single} query on a \emph{single} graph, producing no reusable representation. Deterministic whole-graph embeddings (Graph2Vec~\cite{graph2vec}, GIN~\cite{GIN}, InfoGraph~\cite{infograph}) collapse the possible-world distribution to a point, discarding uncertainty. Merely sampling $k$ possible worlds and embedding each is $k\times$ more costly overall. Worse, the number of distinct local substructures the embedding must represent grows $k$-fold, to $O(k|V|)$, so each is seen far less often and the signal is diluted. Methods built for uncertainty are node-level (URGE~\cite{urge}), supervised and task-specific (UnG-MoCha~\cite{ung-mocha}), or limited to knowledge-graph triples (UKGE~\cite{ukge}). No method occupies the intersection: an unsupervised, task-agnostic framework that embeds an \emph{entire} uncertain graph directly from its probabilistic structure, in linear time, without enumerating possible worlds. We therefore ask a representation-level question: can one fixed-length vector capture enough of an uncertain graph's probability distributional structure to serve as a \emph{reusable} surrogate for downstream learning over uncertain graph collections?

In this work, we introduce Sketch-EWL, the \textit{first} closed-form,
training-free, and deterministic framework for producing fixed-length vector
representations of \textit{entire} uncertain graphs.
Our contributions are as follows.

\smallskip\noindent\textbf{Expected-WL feature map and encoding.}
We propose Expected-WL (E-WL), a probabilistic extension of the
Weisfeiler-Lehman test incorporating first- and second-order
neighborhood statistics derived analytically from edge probabilities.
Its tokens form an explicit feature map whose inner product is an
uncertain graph analogue of the WL subtree kernel. Because the map is
explicit, we compress it with an off-the-shelf, data-independent
count-sketch~\cite{charikar2002,weinberger2009} rather than a learned
encoder, making Sketch-EWL training-free and
inductive. At its core, E-WL extends WL with the first two moments of Bernoulli neighbour counts. To our knowledge, no prior WL variant ingests edge-existence probabilities: the closest, Wasserstein-WL~\cite{wwl}, uses them as averaging weights, which corresponds to our mean-only ablation. Our contribution is the variance channel: it encodes $\sum p^2$, separates neighbourhoods that the mean cannot, and keeps this separation after binning and sketching (Sec.~\ref{sec:meth}).

\smallskip\noindent\textbf{End-to-end guarantees.}
We prove E-WL computes the exact first two moments of neighborhood
label counts under PWS, with node labels fixed across possible worlds, in $O(T\cdot|E|)$ time, with $T$ the number of WL refinement iterations (Theorem~\ref{thm:moments}), that the variance channel strictly refines the mean-only scheme (Proposition~\ref{prop:subsume}),
and that topology-only embeddings are blind to uncertainty
(Theorem~\ref{thm:topo}), with separating power surviving discretization
(App.~\ref{app:hierarchy}). Because the encoder is a linear sketch, these guarantees
carry \emph{end-to-end} to the final embedding
(Lemm.~\ref{lem:iso}, Cor.~\ref{cor:lift}), not just the intermediate tokens.

\smallskip\noindent\textbf{Comprehensive evaluation.}
We evaluate on synthetic benchmarks, four real brain-connectivity
datasets, and 137 Network Repository graphs spanning four orders of
magnitude in size (from hundreds of nodes to tens of millions), against deterministic, GNN, and sampling baselines. We also show that feeding GNNs the same moment
quantities lifts their accuracy in most settings, validating our theory.

\smallskip\noindent This extended version adds full proofs and further experiments that are omitted from the KDD'27 proceedings version.

\section{Preliminaries}
\label{sec:prel}
\begin{definition}[Uncertain graph~\cite{khan}]
An \emph{uncertain graph} $\mathcal{G} = (V, E, p)$ has a node set $V$, an edge set $E$ of unordered pairs $\{u,v\}$, and a probability function $p : E \to (0,1]$ with $p_{uv} := p(\{u,v\})$.
\end{definition}
\begin{figure}[tb!]
    \centering
    \vspace{-0.5cm}
        \includegraphics[width=0.8\linewidth]{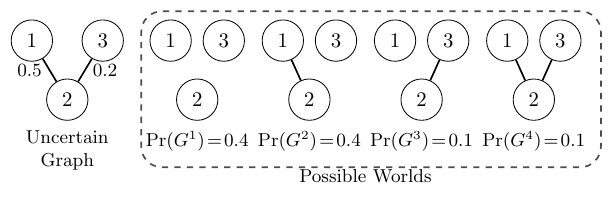}
     \vspace{-0.2cm}
     \captionsetup{font=small}
    \caption{An uncertain graph (left) and its corresponding possible worlds with sampling probabilities (right).}
    \label{fig:uncertain_graph}
    \vspace{-0.4cm}
\end{figure}
Following standard practice~\cite{khan,PWS}, edge existences are mutually independent Bernoulli variables $X_{uv}\sim\mathrm{Bernoulli}(p_{uv})$. Under \emph{Possible World Semantics} (PWS)~\cite{PWS}, $\mathcal{G}$ induces a distribution over $2^{|E|}$ deterministic \emph{possible worlds} $G^\omega=(V,E^\omega)$ with $E^\omega=\{\{u,v\}\in E : X_{uv}(\omega)=1\}$:
\begin{equation}
Pr(G^\omega)=\prod_{\{u,v\}\in E} p_{uv}^{X_{uv}(\omega)}(1-p_{uv})^{1-X_{uv}(\omega)}
\label{eq:pws}
\end{equation}
Any graph statistic is thus a random variable over these worlds (Figure~\ref{fig:uncertain_graph}).

\vspace{-0.8mm}
\paragraph{Expected semantics.}
Under PWS, any structural quantity is a random variable over worlds, and its full distribution requires summing over $2^{|E|}$ worlds (reachability alone is \#P-hard~\cite{valiant1979complexity,Ball1986}), placing uncertain graph analytics in the domain of Probabilistic Query Evaluation (PQE). Crucially, quantities that decompose as sums over independent edges (node degree, subgraph counts) admit exact closed-form moments in $O(|E|)$ time by linearity of expectation~\cite{parchas2015uncertain,grohe2023bag}: the expected degree of $v$ is $\sum_{u\in N(v)}p_{uv}$, with no sampling. This is the computational foundation of E-WL (Sec. \ref{sec:meth}): neighborhood label counts are sums of independent Bernoullis, so their first two moments are exact in linear time.

\vspace{-1mm}
\paragraph{The Weisfeiler--Lehman (WL) kernel.}
The 1-WL color refinement algorithm~\cite{WL-ML} assigns each node $v$ a discrete label $\ell^{(0)}(v)$ from a local property (typically its degree). Then, at iteration $t \geq 1$ it collects the multiset of its neighbors' current labels, sorts it, concatenates its own label, and hashes everything into a new label:
\begin{equation}
\ell^{(t)}(v) \;=\; \mathrm{Hash}\Bigl(\ell^{(t-1)}(v) \,\Vert\, \mathrm{sort}\{(\ell^{(t-1)}(u) : u \in N(v)\}\Bigr).
\label{eq:wl_update}
\end{equation}
After $T$ iterations, $\ell^{(T)}(v)$ encodes the depth-$T$ rooted subtree around~$v$. 1-WL cannot separate all non-isomorphic graphs (e.g., regular graphs with equal degree sequences). Collecting all node labels across iterations $t=0,\ldots,T$ yields the \emph{token multiset}
\begin{equation}
\mathcal{M}(G) = \biguplus_{t=0}^{T}\biguplus_{v\in V}\{\ell^{(t)}(v)\},
\label{eq:g2v_doc}
\end{equation}
where $\uplus$ denotes multiset union (multiplicities are preserved). Equivalently, $\mathcal{M}(G)$ is a \emph{token-count vector} $c(G)\in\mathbb{Z}_{\ge0}^{\mathcal{T}}$ over the \emph{token set} $\mathcal{T}$ of distinct labels, where $c_t(G)$ is the multiplicity of token $t$ and $\lVert c(G)\rVert_1=(T{+}1)|V|$. The classical WL subtree kernel~\cite{wlgraphkernels} measures graph similarity by the inner product of these counts,
\begin{equation}
K(G,G') = \langle c(G),c(G')\rangle = \sum_{t\in\mathcal{T}} c_t(G)\,c_t(G').
\label{eq:wl-kernel}
\end{equation}
Two graphs are similar when they share many labels. Standard WL, however, treats the neighbor set $N(v)$ in Eq.~\eqref{eq:wl_update} as deterministic, with no mechanism for edge existence probabilities. Sec. \ref{sec:meth} lifts the labels (hence $c$ and $K$) to uncertain graphs, and compresses $c(G)$ into a fixed-length vector with a linear sketch.

\vspace{-1mm}
\paragraph{Problem statement.}
We generalize whole-graph embeddings to the uncertain setting: map a \emph{distribution over graphs} (encoded as an uncertain graph $\mathcal{G}$) to a fixed-length vector preserving structural and probabilistic similarity. We target reusable representations for downstream learning over uncertain graph collections (clustering and classification). Rather than the intractable kernel that recomputes WL labels in every possible world, we build a tractable deterministic surrogate: An explicit moment-based feature map (E-WL) that derives a single set of WL labels directly from the edge probabilities and whose inner product instantiates the kernel of Eq.~\eqref{eq:wl-kernel}, compressed by a linear sketch.
\vspace{-0.2cm}
\begin{definition}[Uncertain graph embedding]
Given a collection of undirected uncertain graphs $\mathbb{G} = \{\mathcal{G}_1,\mathcal{G}_2,\dots\}$ without node attributes, and a positive integer $k$ (the embedding dimension), learn a mapping $f\colon \mathbb{G} \to \mathbb{R}^k$ such that graphs with similar structural and probabilistic properties are mapped to nearby points in the k-dimensional space.
\end{definition}

\vspace{-5mm}
\section{Sketch-EWL}
\label{sec:meth}
\begin{figure*}[t] % The asterisk (*) spans the columns; [t] forces top alignment
    \centering
    % width=\textwidth ensures it fills the whole page width
    % \includegraphics[width=\textwidth]{imgs/Untitled Diagram(3).drawio.pdf}
    \includegraphics[width=0.85\textwidth]{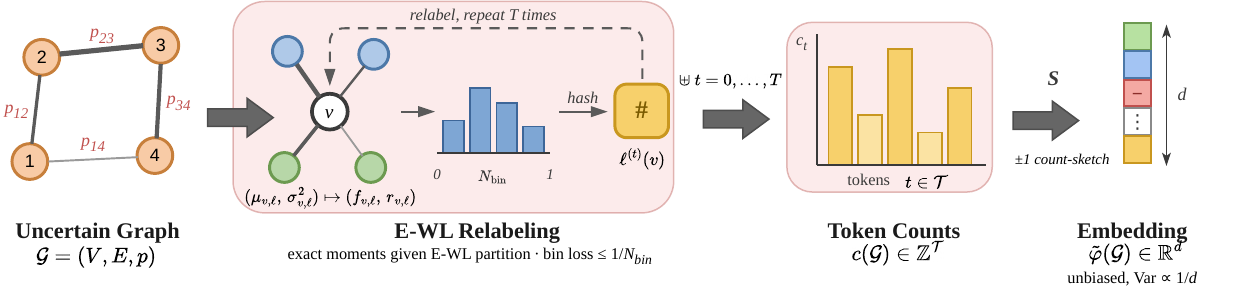}
    \captionsetup{font=small}
    \caption{E-WL colors each node by the closed-form mean and variance of its neighbor-label counts, then bins and hashes them into tokens over $T$ rounds. A fixed $\pm1$ count-sketch $S$ compresses token counts $c(\mathcal{G})$ into an embedding 
    $\tilde\phi(\mathcal{G})$. The guarantees under each stage, exact moments given fixed node labels (Thm.~\ref{thm:moments}), bin loss $\le 1/\Nbin$ (Prop.~\ref{prop:resolution}) and an unbiased sketch with $
\Var\propto 1/d$ (Lem.~\ref{lem:iso}), carry to the final vector.
    }
    \label{fig:framework-figure}
    \vspace{-3mm}
\end{figure*}
Figure~\ref{fig:framework-figure} shows our pipeline. Whole-graph embeddings such as Graph2Vec\cite{graph2vec} color each node by its neighborhood and describe a graph by the histogram of colors, but they assume a fixed graph. On an uncertain graph a node's neighborhood is random, and averaging a color over all $2^{|E|}$ possible worlds is \#P-hard. Our key idea is that this average is unnecessary: The number of neighbors carrying a given color is a sum of independent coin flips, so its \emph{mean} and \emph{variance} are available in closed form based on the edge probabilities in a single pass. Sketch-EWL is a two-stage, fully deterministic pipeline built on this idea. First, \textbf{E-WL} colors each node by these two moments, discretizes them, and hashes the result into a token, repeating for $T$ iterations (Sec.~\ref{sec:node_stats}--\ref{sec:ewl_extractor}). The token multiset forms an explicit feature map $c(\mathcal{G})$ whose inner product is the E-WL kernel (Eq.~\ref{eq:wl-kernel}). Second, a fixed \textbf{count-sketch} compresses $c(\mathcal{G})$ into a $d$-dimensional vector, independently per graph and with no learned parameters, so the embedding is inductive (Sec.~\ref{sec:encoder}). Because every step is closed-form and the sketch is \emph{linear}, the guarantees we state inline (exact moments, a strict gain from the variance channel, and unbiased compression) propagate end-to-end to the final vector, which a learned encoder cannot promise (proofs in App.~\ref{app:hierarchy}).

\vspace{-1.5mm}
\subsection{Uncertain Neighborhood Statistics}
\label{sec:node_stats}
E-WL summarizes each uncertain neighborhood by two closed-form moments read directly from the edge probabilities. For any node $v$, we define its \emph{expected degree} $\mu_v$ and \emph{degree variance} $\sigma_v^2$ as:

\begin{equation}
\mu_v \coloneqq \sum_{u \in N(v)} p_{uv}, \qquad
\sigma_v^2 \coloneqq \sum_{u \in N(v)} p_{uv}(1-p_{uv}).
\label{eq:node_stats}
\end{equation}
The expected degree $\mu_v$ is the expected number of present neighbors, i.e, the sum of edge probabilities over the neighborhood $N(v)$. The degree variance $\sigma_v^2$ captures how unpredictable the neighborhood is: Each edge contributes $p_{uv}(1-p_{uv})$, which peaks at $p=0.5$ (maximum uncertainty) and vanishes near the boundaries of $(0,1]$.

The same idea drives WL relabeling. WL's core step counts, for each label $\ell$, how many of $v$'s neighbors currently carry $\ell$. On an uncertain graph this count is itself random. Writing $\Svl=\{u\in N(v):\ell^{(t-1)}(u)=\ell\}$ for the neighbors labeled $\ell$ at the previous iteration, the number actually present is:
\vspace{-1mm}
\begin{definition}[Neighborhood label count]\label{def:count}
$$\Cvl=\sum_{u\in\Svl}X_{uv}, \quad X_{uv}\sim\Ber(p_{uv})\ \text{independent.}$$
\end{definition}
% \vspace{-2mm}
Since E-WL fixes the set $\Svl$ from the current labels rather than resampling it in each world, $\Cvl$ is a sum of \emph{independent} Bernoullis, i.e.\ a Poisson--Binomial variable. This is precisely what makes it tractable. A generic possible-world quantity is \#P-hard, but the first two moments of a Poisson--Binomial are closed-form. E-WL therefore summarizes each neighbor-label count by its mean $\mvl$ and variance $\svl$, defined exactly as $\mu_v,\sigma_v^2$ (Eq.~\ref{eq:node_stats}) but summed over the label-$\ell$ neighbors $\Svl$ rather than all of $N(v)$. We denote \muwl{} for the mean-only scheme (keeping only $\mvl$) and \ewl{} for the full scheme (also $\svl$). $\G\equiv_\mu\G'$ (resp.\ $\equiv_E$) means the two graphs get identical token multisets under \muwl{} (resp.\ \ewl{}) at every iteration. With the labels fixed across worlds, these moments are \emph{exactly} the possible-world moments of $\Cvl$, in linear time. They are not the moments of WL labels recomputed independently in every world, which is \#P-hard. Freezing the labels is the surrogate step that buys linear time (Sec.~\ref{sec:prel}). 

\begin{theorem}[Moment alignment]\label{thm:moments}
For every $v,\ell,t$, with $\Svl$ fixed by the E-WL labels of iteration $t{-}1$, the following holds: $\mvl=\E[\Cvl]$ and $\svl=\Var[\Cvl]$. The mean identity holds even when edges are correlated. The variance one assumes each edge is present independently with its probability $p_{uv}$, and under positive correlation $\svl$ lower-bounds $\Var[\Cvl]$. All statistics cost $O(T|E|)$ time and $O(|E|$+$|V|T)$
space via one edge-list pass per iteration.
\end{theorem}

\begin{lemma}[Variance under correlated edges]\label{lem:corr}
Suppose the edge indicators $X_{uv}$ keep their marginals $\Ber(p_{uv})$ but may be dependent, and write $\sigma_u^2=p_{uv}(1-p_{uv})$ for $u\in\Svl$. Then $\Var[\Cvl]\le\bigl(\sum_{u\in\Svl}\sigma_u\bigr)^2\le|\Svl|\
,\svl$. If the indicators are pairwise non-negatively correlated, also $\Var[\Cvl]\ge\svl$. All three bounds are attained: the lower one by independent edges, the upper ones by perfectly correlated edges of equal probability.

\end{lemma}

E-WL reads only the edge marginals $p_{uv}$, so its embedding is the same whatever the correlation structure, and real uncertain-graph data typically provide only these marginals, the standard PWS setting~\cite{khan,PWS}. Correlation changes only how $\svl$ should be read: it is then the independent-edge value, and under non-negative correlation the true variance lies between $\svl$ and $|\Svl|\,\svl$ (Lemma~\ref{lem:corr}, proof in App.~
\ref{app:hierarchy}).

This replaces an intractable enumeration over $2^{|E|}$ possible worlds (exact PWS is \#P-hard) with a linear pass, at the asymptotic cost of standard WL. Storing both moments is necessary because the mean alone can be misleading: two nodes with the same expected degree can behave very differently across worlds~\cite{schulz2017probabilistic}. Four neighbors at $p{=}0.5$ and two at $p{=}1.0$ both have expected degree~2, but the former varies between 0 and 4 while the latter is always~2, and the \emph{variance} separates them ($1.0$ vs.\ $0$). The two moments also control the full label-count distribution in both the diffuse (large-$\sigma$) and near-deterministic (small-$\sigma$) regimes (App.~\ref{app:hierarchy}).

\subsection{Probabilistic Label Refinement}
\label{sec:ewl_extractor}

E-WL produces one discrete token per node every iteration. We first describe iteration~0 (base labels), then the iterative refinement for $t \geq 1$. Both stages convert continuous statistics into discrete bins and hash the result into a compact label, analogous to standard WL but incorporating edge probability information.

\emph{Discretization.} To hash a node's continuous moments into a discrete token (just as standard WL hashes an integer neighbor-count), we first round each statistic to one of $N_{bin}$ bins, writing $x^{\mathrm{bin}}$ for its bin index. We bin the four normalized quantities defined below (Eqs.~\ref{eq:base_stats},~\ref{eq:label_normalized}), all of which lie in $[0,1]$ by construction, so the bins are well-defined. The raw moments $\mu_v\in(0,|N(v)|]$ and $\sigma_v^2\in[0,|N(v)|/4]$ are unbounded and never binned directly. The choice of bin spacing follows the shape of each quantity. The normalized degree $\bar\mu_v$ uses a \emph{logarithmic} scale, since on large sparse graphs it is tiny ($\bar\mu_v\approx10^{-4}$ at $|V|=10^5$) and uniform bins would collapse nearly all nodes into the first bin. The three ratios, already spread across $[0,1)$, use a \emph{uniform} binning strategy, the setting under which our quantization guarantees hold (App.~\ref{app:hierarchy}).

\vspace{-2mm}
\subsubsection{Base labels (iteration 0)}
The base label for node $v$ encodes two statistics that summarize its local connectivity and uncertainty:
\begin{equation}
\vspace{-3.5mm}
  \bar{\mu}_v = \frac{\mu_v}{|V|-1}, \qquad
  r_v = \frac{\sigma_v^2}{\mu_v + \epsilon},
\label{eq:base_stats}
\smallskip
\end{equation}

\medskip
where $\epsilon = 10^{-12}$ avoids division by zero for isolated nodes. The \emph{normalized expected degree} $\bar{\mu}_v$ divides the expected degree (Eq.~\ref{eq:node_stats}) by the maximum possible degree $|V|-1$, yielding a value in $[0,1]$ that is comparable across graphs of different sizes. The \emph{uncertainty ratio} $r_v$ measures how uncertain the neighborhood is relative to its expected size: $r_v \approx 0$ when all edges are near-certain ($p \approx 1$), and $r_v$ is large when edges carry high uncertainty. The base label of $v$ is the pair of bin indices $(\bar{\mu}_v^{\mathrm{bin}}, r_v^{\mathrm{bin}})$.

\vspace{-2mm}
\subsubsection{Iterative refinement (iteration $t\geq1$)}
At each iteration $t \geq 1$, node $v$ aggregates information from its neighbors grouped by their current label. For each label class $\ell$ we compute, over the label-$\ell$ neighbor set $S_{v,\ell}^{(t)}$, two quantities: the \emph{expected label mass} $\mu_{v,\ell}$ (sum of edge probabilities to neighbors in $S_{v,\ell}^{(t)}$) and the corresponding \emph{label variance} $\sigma^2_{v,\ell}$:
\begin{equation}
  \mu_{v,\ell} = \sum_{u \in S_{v,\ell}^{(t)}} p_{uv}, \qquad
  \sigma^2_{v,\ell} = \sum_{u \in S_{v,\ell}^{(t)}} p_{uv}(1-p_{uv}).
\label{eq:label_stats}
\end{equation}

These raw quantities are then normalized into the \emph{label mass fraction} $f_{v,\ell}$ and the \emph{label uncertainty ratio} $r_{v,\ell}$:
\begin{equation}
\vspace{-2mm}
  f_{v,\ell} = \frac{\mu_{v,\ell}}{\mu_v + \epsilon}, \qquad
  r_{v,\ell} = \frac{\sigma^2_{v,\ell}}{\mu_{v,\ell} + \epsilon}.
\label{eq:label_normalized}
\smallskip
\end{equation}

The mass fraction $f_{v,\ell}$ is the probabilistic analogue of the WL neighbor count: it measures what fraction of $v$'s expected connectivity comes from label-$\ell$ neighbors. The label uncertainty ratio $r_{v,\ell}$ distinguishes configurations with the same expected mass but different certainty (e.g., three edges at $p{=}0.33$ vs.\ one at $p{=}0.99$ share $\mu_{v,\ell}{\approx}1$ but give $r_{v,\ell}{\approx}0.67$ vs.\ $0.01$).

The new label is produced by hashing together the previous label and the sorted list of neighbor-label tokens:
\begin{equation}
\mathit{label}_t(v) = \mathrm{Hash}\Bigl(\mathit{label}_{t-1}(v) \,\Vert\, \mathrm{sorted}\{(\ell, f_{\!v,\ell}^{\mathrm{bin}}, r_{v,\ell}^{\mathrm{bin}})\}\Bigr).
\label{eq:ewl_hash}
\end{equation}

Each node produces exactly one token per iteration. After $T$ iterations, the graph yields $|V| \times (T+1)$ tokens (including iteration-0 base labels). Sorting by $\ell$ before hashing ensures that the label is invariant to neighbor processing order, so E-WL is permutation-invariant and two isomorphic uncertain graphs produce identical token multisets.

The variance channel $r_{v,\ell}$ is what lets E-WL process the uncertainty that topology hides. On a fixed topology, the mean channel already sees what standard WL cannot, and the variance channel then strictly refines the mean.

\begin{theorem}[Topology-blindness]\label{thm:topo}
If uncertain graphs $\G_1,\G_2$ share $E$ and differ only in $p$, standard WL produces identical
tokens at every iteration. \muwl{} (hence \ewl{}) can separate such pairs.
\end{theorem}

\begin{proposition}[E-WL subsumes $\mu$-WL, continuously]\label{prop:subsume}
With un-binned statistics, $\ell_\mu^{(t)}(v)$ is a function of
$\ell_E^{(t)}(v)$ for all $v,t,\G$. The inclusion $\equiv_E\subsetneq\equiv_\mu$
is strict.
\end{proposition}

From the above, the full label $\ell_E$ determines the mean-only label $\ell_\mu$: one can read $\ell_\mu$ off $\ell_E$, so adding the variance channel never discards the mean, it can only add resolution. The strict inclusion says that it sometimes does add resolution: E-WL separates neighborhoods that share expected mass but differ in spread, whereas $\mu$-WL cannot. Hence full E-WL is, for un-binned statistics, provably at least as discriminative as the mean-only scheme, and sometimes strictly more, matching the experiments, where Sketch-EWL exceeds its mean-only ablation in every clustering setting and in most classification settings. So topology-only embeddings are provably blind to uncertainty (Thm.~\ref{thm:topo}), and every extra separation the variance channel draws reflects a genuine possible-world difference $\Pr_{\G_1}\neq\Pr_{\G_2}$ (App.~\ref{app:hierarchy}).

Proposition~\ref{prop:subsume} is a statement about un-binned statistics. The deployed algorithm bins them, and binning is non-monotone, so the two binned schemes are incomparable rather than nested (App.~\ref{app:quant}). What carries over to the binned algorithm is strictness, together with a resolution limit.

\begin{theorem}[Quantized strictness]\label{thm:quant}
For every $\Nbin \geq 2$, there exist uncertain graphs $\G_1, \G_2$ such that quantized \muwl{} equates them at every iteration, but quantized \ewl{} distinguishes them.
\end{theorem}

\begin{proposition}[Resolution limit]\label{prop:resolution}
For a fixed $\Nbin$, quantized \ewl{} has discrimination resolution $O(1/\Nbin)$: any continuous separation $\Delta > 1/\Nbin$ is preserved, but separations smaller than $1/\Nbin$ may be collapsed. In particular, for
every $\Nbin$ there exist genuinely different uncertain graphs that quantized \ewl{} equates.
\end{proposition}

Hence $\Nbin$ is a tunable accuracy knob, and the variance channel's separating power survives quantization for every $\Nbin\ge2$ (proofs in App.~\ref{app:quant}).

\vspace{-1.5mm}
\subsection{Expected-WL Algorithm}
% \vspace{-0.05cm}

Algorithm~\ref{alg:expected-wl} summarizes E-WL for a single graph: it takes as input $(\mathcal{G}, T, N_{bin})$ and returns the token multiset $\mathcal{M}$ and quantization thresholds $\mathcal{B}$. \emph{Initialization} computes the per-node moments $(\mu_v,\sigma_v^2)$ once, derives the four threshold sets $\mathcal{B}$ from $N_{bin}$ alone, and assigns each node a base label by discretizing $(\bar{\mu}_v, r_v)$. \emph{Refinement} then repeats for $T$ iterations: each node aggregates the per-neighbor-label masses $(\mu_{v,\ell},\sigma^2_{v,\ell})$, normalizes and discretizes them, sorts the resulting triples $(\ell, f_{v,\ell}^{\mathrm{bin}}, r_{v,\ell}^{\mathrm{bin}})$ by $\ell$ for order-invariance, and hashes them together with the previous label (MD5~\cite{rfc1321}) into a new label. All labels are collected into $\mathcal{M}$. Since $\mathcal{B}$ depends only on $N_{bin}$, the same thresholds tokenize any previously unseen graph at inference, with no recomputation.

\vspace{-1.5mm}
\label{algo}
\label{sec:ewl_algo}
\begin{algorithm}[h!]
    \footnotesize
    \caption{Expected Weisfeiler-Lehman for a single graph}
    \label{alg:expected-wl}
    \begin{algorithmic}[1]
        \Require Uncertain Graph $\mathcal{G}=(V,E,p)$, \newline  \hspace*{0.6cm}$T$ iterations, \newline  \hspace*{0.6cm}$N_{bin}$ number of bins
        \Ensure Token multiset $\mathcal{M}$ for $\mathcal{G}$ and quantization thresholds $\mathcal{B}$
        \State Build adjacency lists with $(u, p_{uv})$ for each $v$
        \For{each node $v$}
            \State $\mu_v \leftarrow \sum_{u \in N(v)} p_{uv}$ \Comment{Eq.~\ref{eq:node_stats}}
            \State $\sigma_v^2 \leftarrow \sum_{u \in N(v)} p_{uv}(1-p_{uv})$
        \EndFor
        \State Compute $\bar{\mu}_v, r_v$ for each $v$ \Comment{Eq.~\ref{eq:base_stats}}
        \State Compute thresholds $\mathcal{B}=\{\mathcal{B}_{\bar{\mu}},\mathcal{B}_{r},\mathcal{B}_{f},\mathcal{B}_{r_\ell}\}$ from $N_{bin}$
        \State Assign $\mathit{label}_0(v)$ by discretizing $(\bar{\mu}_v, r_v)$ using $\mathcal{B}_{\bar{\mu}},\mathcal{B}_{r}$
        \State Initialize multiset $\mathcal{M}\leftarrow \emptyset$
        \For{each node $v$}
            \State $\mathcal{M} \leftarrow \mathcal{M} \uplus \{\mathit{label}_0(v)\}$
        \EndFor
        \For{$t = 1$ to $T$}
            \For{each node $v$}
                \For{each $u \in N(v)$}
                    \State Accumulate $\mu_{v,\ell}$ and $\sigma^2_{v,\ell}$ for $\ell = \mathit{label}_{t-1}(u)$
                \EndFor
                \State Compute $f_{v,\ell}$ and $r_{v,\ell}$ \Comment{Eq.~\ref{eq:label_normalized}}
                \State Discretize to $f_{v,\ell}^{\mathrm{bin}}, r_{v,\ell}^{\mathrm{bin}}$ using $\mathcal{B}_{f},\mathcal{B}_{r_\ell}$
                \State Sort $\{(\ell, f_{v,\ell}^{\mathrm{bin}}, r_{v,\ell}^{\mathrm{bin}})\}$ by $\ell$
                \State $\mathit{label}_t(v) \leftarrow \text{MD5}(\mathit{label}_{t-1}(v) \,\Vert\, \text{sorted triples})$
                \State $\mathcal{M} \leftarrow \mathcal{M} \uplus \{\mathit{label}_t(v)\}$
            \EndFor
        \EndFor
        \State \Return $(\mathcal{M},\mathcal{B})$
    \end{algorithmic}
\end{algorithm}
%\smallskip
\vspace{-0.65cm}
\subsection{Deterministic Count-Sketch Encoder}
\label{sec:encoder}
The distinct E-WL tokens form a \emph{token-count vector} $c(\mathcal{G})\in\mathbb{Z}_{\geq 0}^{\mathcal{T}}$ whose inner product is the E-WL kernel $K(\mathcal{G},\mathcal{G}')=\langle c(\mathcal{G}),c(\mathcal{G}')\rangle$, the uncertain graph analogue of the WL subtree kernel. The token set $\mathcal{T}$ is graph-dependent and large. Rather than constructing $c(\mathcal{G})$ explicitly, we compress it with an off-the-shelf \emph{count-sketch}~\cite{charikar2002} (signed feature hashing~\cite{weinberger2009}): a fixed hash sends each token $t$ to a bucket $h(t)\in\{1,\dots,d\}$ and sign $s(t)\in\{+1,-1\}$, and coordinate $j$ accumulates
% \vspace{-0.2cm}
\begin{equation}
\label{eq:sketch}
\tilde{\phi}_j(\mathcal{G})\;=\!\!\sum_{t\,:\,h(t)=j}\!\! s(t)\,c_t(\mathcal{G}),
\qquad j=1,\dots,d,
\end{equation}
with $h,s$ read from a keyed digest, so a single seed specifies the encoder. Collecting the buckets and signs into a fixed matrix $S\in\mathbb{R}^{d\times|\mathcal{T}|}$ writes the sketch as the linear map $\tilde{\phi}(\mathcal{G})=S\,c(\mathcal{G})\in\mathbb{R}^d$. The encoder is thus deterministic, training-free, permutation-invariant, and inductive.

\paragraph{End-to-end guarantees.}
\label{sub:sketch}
Because $S$ is fixed, linear, and data-indepe-ndent, the token-level guarantees carry to the final vector $\tilde\phi(\G)=S\,c(\G)$ (which a learned encoder cannot promise) under the standard bounded-independence properties of a keyed digest (App.~\ref{app:hierarchy}):

\begin{lemma}[Unbiasedness]\label{lem:iso}
$\E\langle\tilde\phi(\G),\tilde\phi(\G')\rangle=K(\G,\G')$ and
$\E\|\tilde\phi(\G)-\tilde\phi(\G')\|^2=\|c(\G)-c(\G')\|^2$.
\end{lemma}

The estimator's variance is $O(1/d)$: every pairwise kernel/dista-nce estimate is unbiased with relative-error standard deviation $\le\sqrt{2/d}$ (see App.~\ref{app:hierarchy}).

\begin{corollary}[Separation lift]\label{cor:lift}
Take a pair of graphs that \ewl{} separates (distinct tokens) but \muwl{} equates (identical tokens).
Under \muwl{} the pair maps to identical sketches deterministically, whereas under \ewl{} it maps to distinct sketches except with probability $O(1/d)$ over the seed. Hence \ewl{}'s token-level separations survive in the final vector with high probability.
\end{corollary}

Exact moments, discretization loss $\le 1/\Nbin$, and unbiased sketching with $\Var\propto 1/d$ is individually bounded and tunable via ($\Nbin,d$), so the guarantee chain of Fig. 2 transports to $\tilde\phi(\G)$. A learned encoder's non-convex objective offers no such guarantee.

\vspace{-2mm}
\subsection{Complexity and Implementation}
\label{sec:complexity}
\label{sec:implementation}
Over $T$ iterations E-WL runs in $O(T|E|)$ time and $O(|E|+|V|T)$ space, and emits $|V|(T{+}1)$ tokens. This matches the asymptotic cost of standard WL, up to a constant factor for the probability-weighted aggregation and discretization. To scale to tens of millions of nodes we hold the graph in Compressed Sparse Row (CSR) form and build the per-iteration mass matrix as a sparse Coordinate (COO) format, populated only at non-zeros, avoiding the $O(|V|\,|\mathcal{L}|)$ blow-up of a dense node-by-label matrix (a $4.8\times$ speedup and $93\times$ memory reduction at ${\sim}1$M edges), and we parallelize the label hashing across cores. Because the count-sketch adds only $O(d)$ memory and the thresholds $\mathcal{B}$ depend only on $N_{bin}$ (computed once and cached), a previously unseen graph is embedded by one E-WL pass plus hashing, with no model to fit. Per-phase timings and per-optimization ablations can be found in Appendix \ref{app:rq3_phases} and \ref{sec:system_optim}.
\vspace{-2mm}
\section{Experiments}
\label{sec:eval}

E-WL recovers the exact PWS moments of its label counts (given fixed node labels) and adds a variance signal the mean alone misses (Thm.~\ref{thm:moments}, Prop.~\ref{prop:subsume}). Whether that signal is discriminative is task-dependent, so we test where it helps through three questions, each tied to concrete evidence.
\textbf{(Q1) Effectiveness} for clustering and classification. We test whether the variance channel is \emph{necessary} on two synthetic benchmarks: \emph{Unc\_Patterns}, where only probability varies, and \emph{Struct\_Prob}, where topology varies too. We then ask how Sketch-EWL compares on four real brain-connectivity benchmarks. Finally, we check whether the same moments help GNNs, the ``-moment'' variants.
\textbf{(Q2) Comparison} against alternative strategies: possible-world sampling and matrix factorization.
\textbf{(Q3) Scalability} on 137 Network Repository graphs up to $59$M nodes and $106$M edges.
Metric definitions, a sensitivity study, and a per-phase bottleneck analysis are deferred to the appendix (\ref{app:metrics},~\ref{sec:rq2},~\ref{app:rq3_phases}).

\vspace{-0.2cm}
\subsection{Experimental Setup}
\label{sec:setup}

All experiments ran on a server with an AMD EPYC 7402 24-Core Processor, 256\,GB RAM, and an NVIDIA A100 GPU (40\,GB), running Ubuntu 22.04. \textbf{Source code, datasets, and experiment scripts are available at \url{https://github.com/nikosandriotis/Sketch-EWL}}.

\subsubsection{Datasets}
\label{sec:datasets}

\textbf{Synthetic clustering datasets.}
We construct two families of synthetic uncertain graphs (Table~\ref{tab:datasets}, top) over Barab\'{a}si--Albert (BA, $m{=}2$)~\cite{BA}, Watts--Strogatz (WS, $k{=}8$, rewire $0.1$)~\cite{Watts1998}, and 2-D grid topologies. Both families label each graph by one of five edge-probability shapes: low- and high-entropy Beta, bimodal, and the two uniform bands $\mathcal{U}[0.3,0.7]$ and $\mathcal{U}[0.1,0.9]$. Four of the five shapes have the same average probability ($\bar{p}{\approx}0.5$), so they can only be told apart by their spread, not their average. To keep the task from being trivial, we deliberately pull the shapes toward a common range so their probability distributions overlap instead of sitting cleanly apart. \emph{Unc\_Patterns} fixes topology to BA and varies only the shape ($5$~classes, no structural cue). \emph{Struct\_Prob} crosses the three topologies with the $5$ shapes ($15$~classes). Both use 10K and 100K nodes per graph (50~graphs/class at 10K, 30 at 100K).

\textbf{Brain Networks (real-world, edge probabilities from connection strengths).}
A connectome represents each brain region as a node and the noisy estimated strength between two regions as an edge probability, so its probabilities come from imaging rather than being injected. We use four datasets from two cohorts~\cite{vohryzek_brain,zirui_huang_2022_6955280} (Table~\ref{tab:datasets}, bottom), each a binary task: awake vs.\ propofol anesthesia (light sedation D1, general D2) and healthy control vs.\ schizophrenia (D3, D4). Edge probabilities are either \emph{functional} (FC: correlation of two regions' fMRI activity) or \emph{structural} (SC: normalized white-matter tract strength from diffusion MRI).These strengths are proxies for edge existence, not calibrated probabilities. Real data rarely carry explicit edge probabilities, and the uncertain-graph literature derives them from observed signals, such as PPI confidence scores~\cite{asthana} or counts and speeds through an exponential CDF~\cite{potamias2010knn,khan,LII}. Prior uncertain-graph work on brain connectivity follows the same convention~\cite{kong2013discriminative,ABIDEUNCERTAIN}. The schizophrenia cohort supplies the same $54$ subjects as both a functional (D3) and structural (D4) connectome ($234$--$463$ regions), so the benchmark spans both how connectivity is measured and graph size. We keep edges above probability $0.2$~\cite{rubinov2010complex}.

\textbf{Network Repository (real-world graphs, benchmark probability assignment).}
To test scalability on diverse real-world topologies, we use 137 graphs from the Network Repository~\cite{nr}, spanning 12 domains (social, temporal, biological, collaboration, web, infrastructure, among others). The graphs range from hundreds to tens of millions of nodes. The two largest are different graphs: socfb-uci-uni has the most nodes (${\sim}58.8$M nodes, ${\sim}92.2$M edges), while soc-orkut has the most edges (${\sim}106.3$M edges, ${\sim}3$M nodes). The largest occupy up to 60 GiB on disk. Edge probabilities are assigned using the exponential CDF $p(u,v) = 1 - e^{-w/\lambda}$ ($\lambda{=}2$), the standard benchmark methodology in prior uncertain graph studies~\cite{potamias2010knn,khan,LII}. This mapping converts a non-negative edge weight $w$ into a probability in $(0,1)$: higher weights yield higher probabilities, reflecting stronger/more reliable connections. These graphs carry no labels and test scalability, not accuracy (Sec.~\ref{sec:rq3}).

\begin{table}[h!]
\vspace{-0.3cm}
\centering
\caption{Datasets. \emph{Top}: synthetic clustering benchmarks. \emph{Bottom}: real brain networks ($n$ graphs; FC/SC functional-structural connectivity; all binary classification, edges thresholded at $p<0.2$).}
\label{tab:datasets}
\footnotesize
\renewcommand{\arraystretch}{1.05}
\setlength{\tabcolsep}{3pt}
\begin{tabular}{@{}lcccc@{}}
\toprule
\textbf{Dataset} & \textbf{\#Clust.} & \textbf{Structure} & \textbf{Prob.\ classes} & \textbf{Focus} \\
\midrule
Unc\_Patterns\ & 5 & BA & 5 shapes & Uncertainty \\
Struct\_Prob & 15 & BA, WS, Grid & 5 shapes & Struct.+prob. \\
\bottomrule
\end{tabular}
\\[3pt]
\setlength{\tabcolsep}{2.5pt}
\begin{tabular}{@{}lllccc@{}}
\toprule
\textbf{ID} & \textbf{Source} & \textbf{Task} & $n$ & \textbf{Nodes} & \textbf{Mod.} \\
\midrule
D1 & ~\cite{zirui_huang_2022_6955280} & Awake vs.\ propofol sedation & 52 & 400 & FC \\
D2 & ~\cite{zirui_huang_2022_6955280} & Awake vs.\ propofol anesthesia & 46 & 400 & FC \\
D3 & ~\cite{vohryzek_brain} & Ctrl vs.\ schizophrenia & 54 & 234 & FC \\
D4 & ~\cite{vohryzek_brain} & Ctrl vs.\ schizophrenia & 54 & 463 & SC \\
\bottomrule
\end{tabular}
\vspace{-1em}
\end{table}
\vspace{-0.1cm}

\subsubsection{Baselines}
\label{sec:baselines}

We compare against the four baseline families named in our contributions: \emph{deterministic} whole-graph embeddings (the WL-based methods below, which span topology-only, mean-only, and full mean--variance features), \emph{GNN} embeddings, a \emph{sampling} baseline (Possible-Worlds Sampling, PW$_k$), and a \emph{matrix-factorization} baseline (URGE).

\textbf{Deterministic (WL-based) methods.}
Graph2Vec~\cite{graph2vec} is the original WL-based graph embedding. It treats each edge as simply present or absent. \textbf{Sketch-WL} pairs the deterministic WL algorithm with our encoder. \textbf{Sketch-EWL$_\mu$} runs the full E-WL algorithm but keeps only the expected mass $\mu_{v,\ell}$ and drops the variance term, giving a ``probability-as-weights'' baseline. \textbf{Sketch-EWL} is our full proposed method, with both mean and variance features.

\textbf{GNN baselines.}
\textbf{GINE}~\cite{Hu*2020Strategies} and \textbf{InfoGraph-GINE (IG)}~\cite{infograph} are two representative GNN embedders, one contrastive and one mutual-information based. We adapt both to read the continuous edge probabilities during message passing and pool the node states into a graph vector. To test whether a GNN with richer neighborhood statistics can match E-WL, we add \textbf{GINE+PNA}~\cite{PNA}, a multi-aggregator variant fed \emph{both} moments as edge features, $p_{uv}$, and $p_{uv}(1{-}p_{uv})$ (the same quantities E-WL computes in closed form). Finally, \textbf{GINE-moment} and \textbf{IG-moment} additionally append our per-node moments $(\mu_v,\sigma_v^2)$ as node features, isolating whether handing a learned encoder our moments closes the gap.

\textbf{Sampling baselines.}
Sample $k$ deterministic graphs from each uncertain graph (each edge independently with probability $p$), run standard Graph2Vec on each sample, and average the embeddings. This is the most direct way to apply an existing whole-graph method under PWS. We test $k \in \{10, 50, 100, 1000\}$ in Q2 (Sec. ~\ref{sec:rq3_competing}). To separate sampling from Doc2Vec training, PW-Sketch-WL$_k$ instead runs our deterministic Sketch-WL on each sampled world and averages the sketches, with no training.

\textbf{URGE + Pooling.}
URGE~\cite{urge} learns node-level embeddings via Stochastic Gradient Descent (SGD) on the Expected Jaccard Similarity matrix. Since it produces node embeddings, we aggregate to graph level via mean and sum pooling~\cite{GIN}. Evaluated in Q2 (Sec. ~\ref{sec:rq3_competing}).

\vspace{-0.2cm}
\subsubsection{Default Parameters}
\label{sec:defaults}
Sketch-EWL is training-free, so we fix its hyperparameters \emph{a priori} rather than tuning per dataset.  They are set once per task family by a simple rule. $T$ follows neighbourhood size:
 one hop reaches $32$--$45\%$ of the nodes on the functional brain graphs, so the brain family uses $T{=}1$ (also on the sparser D4), while the synthetic graphs (mean degree $4$--$8$) use $T{=}3$. With one round, resolution must come from the bins (Prop.~\ref{prop:resolution}), hence finer bins ($\Nbin{=}32$) and a wider sketch ($d{=}256$, matching the $4{\times}64$-d GNN embeddings). All WL-based methods (Graph2Vec, Sketch-WL, Sketch-EWL$_\mu$, Sketch-EWL) share one WL backbone ($T{=}3$, $N_{bin}{=}16$, $d{=}128$; brain: $T{=}1$, $N_{bin}{=}32$, $d{=}256$) and differ only in their probability features, isolating the effect of those features. App.~\ref{sec:rq2} sweeps $N_{bin}$ and $d$. Brain results are flat around $\Nbin{=}32$. GNN baselines use 4 layers with $\textit{hidden\_dim}{=}32$, matching the concatenated embedding to the $128$-d sketch, trained for $100$ epochs. Graph2Vec's Doc2Vec runs $10$ epochs (enough for $250+$ graphs, set to 100 for smaller corpora).

%----------------------------------------------------------------------
\vspace{-0.4cm}
\subsection{Q1: Effectiveness of Sketch-EWL}
\label{sec:rq1}
%----------------------------------------------------------------------

We evaluate Sketch-EWL on two whole uncertain graph tasks: unsupervised clustering, and supervised classification that are commonly used for showcasing embedding quality.

\vspace{-0.2cm}
\subsubsection{Unsupervised Clustering}
\label{sec:exp_clustering}
We first test whether embeddings naturally separate graph classes in an unsupervised setting, using only the final vectors without access to class information.

\textbf{Setup.}
We evaluate on Unc\_Patterns ($K{=}5$) and Struct\_Prob ($K{=}15$) at both 10K and 100K nodes per graph using default parameters. All experiments are repeated over 5 random seeds. We L2-normalize the embeddings so that clustering operates on angular similarity (cosine) rather than Euclidean distance, avoiding artifacts from varying vector magnitudes, and apply $k$-means with $n_{\text{init}}{=}10$ random restarts, reporting Adjusted Rand Index (ARI) and V-measure. All embeddings are produced without class information. The sketch encoders are additionally training-free and embed each graph independently, so nothing is fitted on the collection. At the 100K scale, the GNN baselines use batch size 16 to fit GPU memory. Since unsupervised clustering has no labelled validation set, we train each GNN for 200 epochs at two learning rates and report the better run by ARI, which favours the baselines (Table~\ref{tab:clustering}).

\textbf{Results.}
Sketch-EWL is never outperformed (tied with the retrained IG-moment on Unc\_Patterns at 100K) (Table~\ref{tab:clustering}), reaching perfect ARI and V-measure at 100K and $0.90$--$0.97$ ARI at 10K, with zero variance across seeds (the encoder is deterministic, so only the $k$-means initialization is random). The two probability-blind methods cluster at chance on Unc\_Patterns (ARI ${\approx}{-}0.015$ for both Graph2Vec and Sketch-WL): with topology shared across classes, a topology-only embedding carries no signal (the empirical counterpart of Theorem~\ref{thm:topo}). On Struct\_Prob, where topology varies across classes, they recover at most ARI $0.20$.

The probabilistic channels add discriminative power validating our theory. The parameter-free mean-only ablation Sketch-EWL$_\mu$ recovers most of the structure (ARI $0.750$--$0.929$ on Unc\_Patterns, $0.793$--$0.834$ on Struct\_Prob) and rivals the best trained GNN, within $0.08$ ARI of it in every setting and ahead on Struct\_Prob at 10K. Adding the variance channel improves on the mean-only ablation in every cell (by up to $+0.22$ ARI) and completes the separation to $1.000$ at 100K, the empirical counterpart of our theory: The variance channel's separating power survives quantization and the sketch (App.~\ref{app:hierarchy}). The gain persists at the 200--500-node sizes of the brain graphs, where it is largest at 200 nodes ($+0.34$ ARI on Unc\_Patterns, $+0.27$
 on Struct\_Prob, App.~\ref{sec:rq2}).

 GNNs consuming the raw edge probabilities as continuous edge features reach at most ARI $0.88$ (InfoGraph, Struct\_Prob at 100K), and the multi-aggregator GINE+PNA fed both moments as edge features does no better. Injecting our closed-form moments as edge and node features lifts the GNNs in seven of eight cells (the ``-moment'' rows, e.g., GINE improves from $0.369$
to $0.589$ on Unc\_Patterns at 10K), making IG-moment the strongest learned baseline in three of the four settings. Adequately trained, it matches Sketch-EWL on Unc\_Patterns at 100K, but at about $25\times$ the runtime ($987$\,s per seed on an A100 vs.\ $40$\,s on CPU). Elsewhere the best GNN trails Sketch-EWL by $0.11$--$0.17$ ARI. A learned encoder thus matches E-WL only when handed our moments, and at a much higher cost.

%----------------------------------------------------------------------
\begin{table}[h!]
\vspace{-1em}
\centering
\caption{Clustering ARI / V-measure (mean $\pm$ std over 5~seeds) on \emph{Unc\_Patterns} ($K{=}5$, same topology, varying probabilities) and \emph{Struct\_Prob} ($K{=}15$, 3~topologies $\times$ 5~probability patterns). \textbf{Bold}: best method; \underline{second}: second best; GNN rows other than GINE+PNA: $200$ epochs, $3$ seeds, the better of $\mathrm{lr}\in\{10^{-3},4{\cdot}10^{-3}\}$ by ARI ($^\dagger$: $4{\cdot}10^{-3}$), which favours the baselines. GINE+PNA keeps the $100$-epoch protocol (about $25$ GPU-hours at 100K under the rerun protocol).}
\label{tab:clustering}
\footnotesize
\setlength{\tabcolsep}{3pt}
\begin{tabular}{lcccc}
\toprule
& \multicolumn{2}{c}{\textbf{10K nodes}} & \multicolumn{2}{c}{\textbf{100K nodes}} \\
\cmidrule(lr){2-3} \cmidrule(lr){4-5}
\textbf{Method} & \textbf{ARI} & \textbf{V-Meas.} & \textbf{ARI} & \textbf{V-Meas.} \\
\midrule
\multicolumn{5}{@{}l}{\emph{Unc\_Patterns} ($K{=}5$)}\\
Graph2Vec       & $-$.015 $\pm$ .000 & 0.000 $\pm$ .000 & $-$.014 $\pm$ .000 & 0.000 $\pm$ .000 \\
Sketch-WL       & $-$.014 $\pm$ .001 & 0.000 $\pm$ .000 & $-$.014 $\pm$ .001 & 0.000 $\pm$ .000 \\
Sketch-EWL$_\mu$       & 0.750 $\pm$ .002 & 0.831 $\pm$ .003 & \underline{0.929 $\pm$ .027} & \underline{0.936 $\pm$ .021} \\
Sketch-EWL       & \textbf{0.969 $\pm$ .015} & \textbf{0.970 $\pm$ .010} & \textbf{1.000 $\pm$ .000} & \textbf{1.000 $\pm$ .000} \\
GINE            & 0.369 $\pm$ .013$^\dagger$ & 0.549 $\pm$ .055 & 0.396 $\pm$ .137 & 0.541 $\pm$ .139\\
GINE-moment  & 0.589 $\pm$ .161 & 0.712 $\pm$ .109 & 0.555 $\pm$ .102$^\dagger$ & 0.685 $\pm$ .074\\
InfoGraph(IG) & 0.727 $\pm$ .041$^\dagger$ & 0.814 $\pm$ .034 & 0.751 $\pm$ .010$^\dagger$ & 0.854 $\pm$ .019 \\
IG-moment  & \underline{0.797 $\pm$ .071} & \underline{0.856 $\pm$ .040} & \textbf{1.000 $\pm$ .000} & \textbf{1.000 $\pm$ .000} \\
GINE+PNA  & 0.338 $\pm$ .164 & 0.471 $\pm$ .144 & 0.335 $\pm$ .118 & 0.485 $\pm$ .117 \\
% NetMF-P  & 0.637 $\pm$ .000 & 0.774 $\pm$ .000 & --- & --- \\
\midrule
\multicolumn{5}{@{}l}{\emph{Struct\_Prob} ($K{=}15$)}\\
Graph2Vec       & 0.102 $\pm$ .055 & 0.315 $\pm$ .118 &  0.026 $\pm$ .051 & 0.157 $\pm$ .117 \\
Sketch-WL       & 0.192 $\pm$ .002 & 0.442 $\pm$ .003 & 0.196 $\pm$ .004 & 0.447 $\pm$ .006 \\
Sketch-EWL$_\mu$       & \underline{0.793 $\pm$ .011} & 0.910 $\pm$ .002 & 0.834 $\pm$ .015 & 0.929 $\pm$ .001 \\
Sketch-EWL       & \textbf{0.896 $\pm$ .009} & \textbf{0.961 $\pm$ .006} & \textbf{1.000 $\pm$ .000} & \textbf{1.000 $\pm$ .000} \\
GINE            & 0.662 $\pm$ .020$^\dagger$ & 0.828 $\pm$ .025 & 0.714 $\pm$ .027 & 0.864 $\pm$ .023\\
GINE-moment  & 0.770 $\pm$ .002 & \underline{0.915 $\pm$ .001} & 0.769 $\pm$ .002 & 0.916 $\pm$ .002\\
InfoGraph(IG) & 0.731 $\pm$ .036 & 0.881 $\pm$ .019 & \underline{0.879 $\pm$ .032$^\dagger$} & \underline{0.950 $\pm$ .010} \\
IG-moment  & 0.785 $\pm$ .043$^\dagger$ & 0.913 $\pm$ .019 & 0.833 $\pm$ .083 & 0.936 $\pm$ .027\\
GINE+PNA  & 0.742 $\pm$ .026 & 0.887 $\pm$ .018 & 0.680 $\pm$ .039  & 0.850 $\pm$ .030 \\
% NetMF-P  & 0.681 $\pm$ .005 & 0.837 $\pm$ .001 & --- & --- \\
\bottomrule
\end{tabular}
\end{table}
% \vspace{-3em}

\subsubsection{Supervised Classification}
\label{sec:exp_classification}

\textbf{Brain network benchmark.}

Each task is a clinical read-out from a single brain scan. Detecting consciousness under anesthesia, and screening for schizophrenia, both from the connectome. A more accurate embedding means a more accurate automated diagnosis.  Because these edge probabilities come from imaging rather than being injected, this benchmark tests whether reading connection strengths as existence probabilities is useful in practice. Every method receives the same $p$, under both functional and structural scans.

\textbf{Setup.}
This experiment is fully inductive. Each method embeds all graphs once with no class information, and we evaluate via 5-fold stratified CV repeated 10~times (50~folds), using a random forest ($300$ trees) as downstream classifier. For the count-sketch methods there is nothing to fit. The embedding is a fixed, deterministic function of the graph, so training and held-out graphs pass through exactly the same map. For the learned baselines, the encoder is fit on the training fold only and held-out graphs are inferred, with no held-out graph influencing any embedding. Sketch-EWL uses $T{=}1$, $N_{bin}{=}32$, $d{=}256$. GNN baselines use $\textit{hidden}{=}64$, 4~layers, 100~epochs.

%----------------------------------------------------------------------

\textbf{Results.}
\looseness=-1
Table~\ref{tab:brain_class} reports accuracy and AUC. Sketch-EWL attains the highest mean accuracy on all four datasets (up to $84.8\%$, with $0.941$~AUC, on D2). On AUC it is ahead of every GNN on D1--D3 and trails only GINE on D4, by $0.009$. GINE+PNA is the strongest GNN on the propofol cohort (D1, D2) and comes within $0.002$ of Sketch-EWL in D2 accuracy. GINE-moment and GINE lead on the schizophrenia cohort (D3, D4). Feeding the E-WL moments to the GNNs changes their accuracy by at most $0.03$, in both directions. Regarding significance: The four tasks are derived from two cohorts of roughly 23--27 and 54 participants (D1/D2 are within-subject awake vs.\ propofol pairs and D3/D4 the functional and structural connectomes of a single cohort) so per-dataset margins are underpowered and the four tasks are not independent samples. We therefore test the per-fold differences with the corrected resampled $t$-test~\cite{NadeauBengio2003}, which accounts for the overlap between cross-validation training sets, and correct across the four datasets with Benjamini--Hochberg~\cite{benjamini1995controlling}. None of the $40$ Sketch-EWL vs.\ GNN differences is significant ($p>0.05$ each), and $39$ of them favour Sketch-EWL (intervals vs.\ GINE+PNA in Table~\ref{tab:brain_class}). Without any training, Sketch-EWL thus performs on par with the strongest learned encoders, on corpora ($46$--$54$ graphs) too small to separate the methods reliably. Since D1 and D2 contain an awake and a propofol scan of each subject, we also hold out one subject at a time (leave-one-subject-out, $26$ and $23$ folds): Sketch-EWL reaches $73.1\%$ accuracy ($0.865$~AUC) on D1 and $87.0\%$ ($0.913$) on D2, compared with $77.7\%
$ and $84.8\%$ under the 5-fold protocol. 
\begin{table}[h!]
  \centering
  \footnotesize
  \caption{Classification on brain networks. Accuracy (top) and AUC (bottom) per dataset: mean $\pm$ std over 50~CV folds (5-fold $\times$ 10~repeats). \textbf{Bold}: best; \underline{second}: second best. CI rows: $95\%$ confidence interval of the per-fold difference Sketch-EWL minus Sketch-EWL$_\mu$ (the variance channel) or minus GINE+PNA, from the corrected resampled $t$-test over the $50$ folds~\cite{NadeauBengio2003}; the difference is the interval's midpoint. $^*$: significant after Benjamini--Hochberg correction over the four datasets~\cite{benjamini1995controlling}.}
\label{tab:brain_class}
  \setlength{\tabcolsep}{4pt}
  \renewcommand{\arraystretch}{1}
  \begin{tabular}{@{}c l cccc@{}}
    \toprule
      & & \textbf{D1} & \textbf{D2} & \textbf{D3} & \textbf{D4}\\
      & & {\scriptsize(400, FC)} & {\scriptsize(400, FC)} & {\scriptsize(234, FC)} & {\scriptsize(463, SC)}\\
    \midrule
    \multirow{11}{*}{\rlab{Accuracy}}
       & Graph2Vec  & \val{.607}{.173}    & \val{.791}{.124}    & \val{.518}{.151}    & \val{.512}{.120}\\
      & Sketch-WL  & \val{.539}{.133}    & \val{.735}{.122}    & \val{.562}{.140}    & \val{.470}{.151}\\
      & Sketch-EWL$_\mu$ & \val{.517}{.121} & \val{.760}{.128}    & \val{.490}{.109}    & \second{.624}{.126}\\
      & Sketch-EWL      & \best{.777}{.127}   & \best{.848}{.109}   & \best{.640}{.113}   & \best{.631}{.141}\\
    \cmidrule(lr){2-6}
       & GINE       & \val{.661}{.150}    & \val{.807}{.118}    & \val{.585}{.130} & \val{.611}{.167}\\
      & GINE-moment       & \val{.655}{.132}    & \val{.792}{.120}    & \second{.614}{.134} & \val{.582}{.141}\\
      & GINE+PNA       & \second{.697}{.125}    & \second{.846}{.105}    & \second{.614}{.122} & \val{.595}{.145}\\
      & InfoGraph(IG)  & \val{.601}{.163}    & \val{.778}{.127}    & \val{.563}{.143}    & \val{.554}{.172}\\
      & IG-moment       & \val{.616}{.143}    & \val{.778}{.132}    & \val{.588}{.133} & \val{.573}{.155}\\
       \cmidrule(lr){2-6}
      & {\scriptsize CI vs.\ EWL$_\mu$} & {\scriptsize[.07,.45]$^*$} & {\scriptsize[$-$.04,.21]} & {\scriptsize[$-$.02,.32]} & {\scriptsize[$-$.17,.18]}\\
      & {\scriptsize CI vs.\ GINE+PNA} & {\scriptsize[$-$.11,.27]} & {\scriptsize[$-$.10,.11]} & {\scriptsize[$-$.14,.19]} & {\scriptsize[$-$.10,.18]}\\
    \midrule
    \multirow{11}{*}{\rlab{AUC}}
      & Graph2Vec  & \val{.669}{.171} & \val{.870}{.106}    & \val{.543}{.183}    & \val{.567}{.181}\\
      & Sketch-WL  & \val{.593}{.141}    & \val{.800}{.148}    & \val{.587}{.144}    & \val{.466}{.187}\\
      & Sketch-EWL$_\mu$ & \val{.516}{.177}    & \val{.847}{.129} & \val{.488}{.109} & \best{.659}{.160}\\
      & Sketch-EWL       & \best{.860}{.103}   & \best{.941}{.068}   & \best{.665}{.131}   & \val{.634}{.163}\\
    \cmidrule(lr){2-6}
      & GINE       & \val{.699}{.135}    & \val{.901}{.092}    & \val{.594}{.153}    & \second{.643}{.199}\\
      & GINE-moment       & \val{.707}{.159}    & \val{.898}{.093}    & \second{.645}{.147} & \val{.605}{.181}\\
      & GINE+PNA       & \second{.733}{.146}    & \second{.912}{.084}    & \val{.633}{.156} & \val{.614}{.179}\\
      & InfoGraph(IG)  & \val{.682}{.162}    & \val{.886}{.096}    & \val{.601}{.171}    & \val{.589}{.185}\\
      & IG-moment       & \val{.676}{.168}    & \val{.893}{.101}    & \val{.615}{.158} & \val{.596}{.196}\\
    \cmidrule(lr){2-6}
      & {\scriptsize CI vs.\ EWL$_\mu$} & {\scriptsize[.13,.56]$^*$} & {\scriptsize[$-$.00,.19]} & {\scriptsize[.01,.35]} & {\scriptsize[$-$.25,.20]}\\
      & {\scriptsize CI vs.\ GINE+PNA} & {\scriptsize[$-$.06,.31]} & {\scriptsize[$-$.06,.11]} & {\scriptsize[$-$.17,.23]} & {\scriptsize[$-$.14,.18]}\\
    \bottomrule
    % \vspace{-0.8cm}
  \end{tabular}
\end{table}

\looseness=-1
Adding the variance channel improves on the mean-only ablation in accuracy on all four datasets and in AUC on three. The gain is largest, and significant after correction, on D1 ($+0.26$ accuracy, $+0.34$ AUC, Table~\ref{tab:brain_class}).
It is positive on D2 and D3 (on D3 AUC, $+0.18$, significant before correction only) and absent on D4 ($+0.01$ accuracy, $-0.03$ AUC), the only structural connectome and by far the sparsest graph (mean degree $29$ vs.\ $106$--$158$). Sketch-EWL$_\mu$ falls below the probability-blind Sketch-WL on D1 and D3, because at the binned level neither scheme refines the other. Binning is non-monotone (App.~\ref{app:hierarchy}), thus $\mu$-binning can split WL classes without adding class-relevant signal. The full method escapes this: its variance channel carries the orthogonal statistic $\sum p_i^2$ (App.~\ref{app:hierarchy}), which adds signal or stays neutral, so Sketch-EWL stays above Sketch-WL on every dataset and metric.
\vspace{-0.2cm}

\begin{table}[h!]
\vspace{-2mm}
\centering
\caption{Q2 results on Unc\_Patterns (1K nodes, 5 classes).
Classification: mean $\pm$ std over 5-fold $\times$ 5-seed CV (25 folds).
Clustering: mean $\pm$ std over 5 KMeans seeds on full-corpus embeddings.
\textbf{Bold}: best. Chance accuracy${\approx}$0.200. PW-Sketch-WL: Sketch-WL on each of $k$ sampled worlds, sketches averaged (no Doc2Vec).}
\label{tab:q3_results}
\footnotesize
\renewcommand{\arraystretch}{1.15}
\setlength{\tabcolsep}{3.5pt}
\begin{tabular}{lccccr}
\toprule
 & \multicolumn{2}{c}{\textbf{Classification}} & \multicolumn{2}{c}{\textbf{Clustering}} & \\
\cmidrule(lr){2-3} \cmidrule(lr){4-5}
\textbf{Method} & \textbf{Acc} & \textbf{F1} & \textbf{ARI} & \textbf{V-meas.} & \textbf{Time (s)} \\
\midrule
Sketch-WL      & .200${\pm}$.000 & .112${\pm}$.017 & -.014${\pm}$.001 & .000${\pm}$.000 & 0.5 \\
Sketch-EWL$_\mu$      & .598${\pm}$.044 & .603${\pm}$.045 & .678$\pm$.021 & .757${\pm}$.020 & 0.4 \\
Sketch-EWL      & \textbf{.774${\pm}$.042} & \textbf{.770${\pm}$.045} & \textbf{.749${\pm}$.020} & \textbf{.842${\pm}$.014} & 0.5 \\
\midrule
PW\textsubscript{10}   & .392${\pm}$.053 & .343${\pm}$.055 & .377${\pm}$.010 & .532${\pm}$.008 & 96 \\
PW\textsubscript{50}   & .306${\pm}$.049 & .255${\pm}$.062 & .446${\pm}$.001 & .604${\pm}$.001 & 542 \\
PW\textsubscript{100}  & .226${\pm}$.057 & .177${\pm}$.058 & .421${\pm}$.002 & .590${\pm}$.001 & 1{,}128 \\
PW\textsubscript{1000}\textsuperscript{$\dagger$} & .200 & .067 & --- & --- & 92{,}434 \\
\midrule
PW-Sketch-WL\textsubscript{10}   & .352${\pm}$.048 & .349${\pm}$.043 & .154${\pm}$.003 & .328${\pm}$.002 & 4 \\
PW-Sketch-WL\textsubscript{50}   & .404${\pm}$.064 & .404${\pm}$.062 & .155${\pm}$.003 & .331${\pm}$.002 & 21 \\
PW-Sketch-WL\textsubscript{100}  & .428${\pm}$.040 & .425${\pm}$.031 & .159${\pm}$.002 & .331${\pm}$.002 & 41 \\
PW-Sketch-WL\textsubscript{1000} & .380${\pm}$.034 & .368${\pm}$.029 & .158${\pm}$.003 & .333${\pm}$.002 & 411 \\
\midrule
URGE\textsubscript{mean} & .191${\pm}$.038 & .180${\pm}$.040 & $-.002$${\pm}$.006 & .018${\pm}$.007 & 3{,}476 \\
URGE\textsubscript{sum} & .183${\pm}$.030 & .174${\pm}$.032 & $-.005$${\pm}$.004 & .008${\pm}$.011 & 3{,}410 \\
\bottomrule
\multicolumn{6}{l}{\textsuperscript{$\dagger$}\scriptsize Single fold; 100 Doc2Vec epochs.}
\end{tabular}
\vspace{-7mm}
\end{table}
\subsection{Q2: Comparison with Alternative Uncertain Graph Embedding Strategies}
\label{sec:rq3_competing}

We compare Sketch-EWL against the two alternative strategies introduced in section ~\ref{sec:baselines}: Possible-Worlds Sampling (PW$_k$) and URGE + Mean Pooling.

\textbf{Setup:}
\label{sec:rq3_competing_dataset}
We use Unc\_Patterns (BA, $m{=}2$) at $|V|{=}1{,}000$ nodes per graph (50 graphs per class, 5 classes, 250 total). We use a smaller scale than Q1 because URGE requires an independent EJS computation and SGD optimization per graph: a single invocation takes ${\sim}4$\,s at 1K nodes and ${\sim}85$\,s at 10K, making the full cross-validation protocol computationally prohibitive at larger scales.

We follow the same classification and clustering protocols as Q1. For PW$_k$, the Doc2Vec model is fit on the $k \times |\text{train}|$ sampled worlds. Test embeddings are obtained by sampling $k$ worlds and averaging their inferred vectors. For URGE, each graph is embedded on its own: SGD on that graph's Expected-Jaccard matrix yields node embeddings, which we then mean/sum-pool into a single graph vector. No training crosses graphs, so the train/test split affects only the downstream classifier. For URGE we use the defaults from the original implementation~\cite{urge}. All WL-based methods use default parameters.

\textbf{Results:}
\label{sec:rq3_competing_results}
\label{sec:rq3_competing_design}
Table~\ref{tab:q3_results} reports classification and clustering results.
Among the WL-based methods, the channel trend from Q1 reappears:
probability-blind Sketch-WL is at chance (accuracy $0.200$, ARI
$-0.014$), the mean-only Sketch-EWL$_{\mu}$ recovers most of the
structure ($0.598$, ARI $0.678$), and full Sketch-EWL is best on both
tasks ($0.774$, ARI $0.749$) in $0.5$\,s. Possible-Worlds sampling
never approaches Sketch-EWL, and instead of benefiting from more worlds, degrades as $k$ grows: Accuracy falls from $0.392$ ($k{=}10$) to $0.226$ ($k{=}100$) as the $O(k \cdot |V|)$ token vocabulary progressively
overwhelms Doc2Vec, while its clustering ARI stays near $0.4$. Removing Doc2Vec does not close the gap: PW-Sketch-WL stays below even the mean-only Sketch-EWL$_\mu$ at every $k$ (accuracy at most $0.428$, ARI $0.154$--$0.159$, flat in $k$), suggesting that averaged per-world WL histograms keep less of the probability shape than the closed-form moments. URGE is at chance under both poolings.
It learns each graph's node embeddings independently from a random initialization, and the pooled graph vectors live in incomparable coordinate systems,
making per-graph node embedding fundamentally unsuited to whole-graph
comparison. Sketch-EWL is thus the most accurate method and
fastest method by orders of magnitude (0.5s vs. 1128s).
% \vspace{-0.5cm}
\begin{figure}[h!]
    \centering
    \includegraphics[width=\columnwidth]{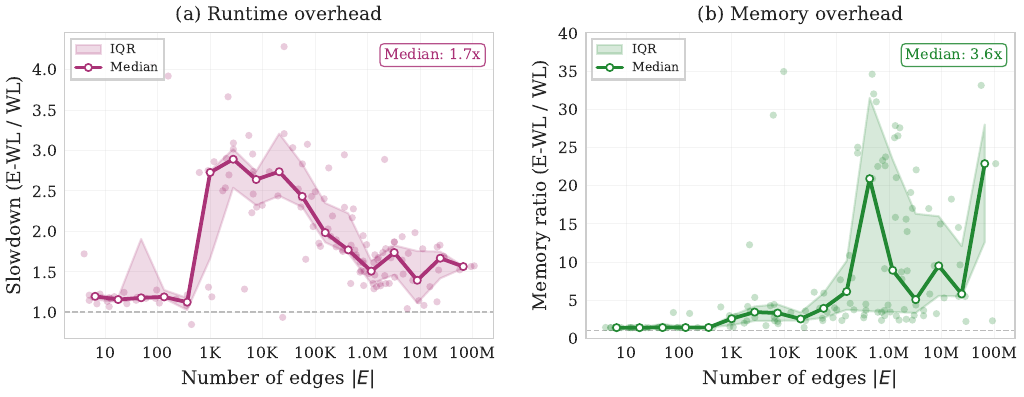}
    % \vspace{-5.mm}
    \captionsetup{font=small}
    \caption{E-WL overhead on 137 Network Repository graphs. (a)~Runtime slowdown vs.\ $|E|$ w/ rolling median \& interquartile range. (b)~Memory ratio vs.\ $|E|$. Both overheads are bounded \& stable across 4 orders of magnitude in graph size.}
    \label{fig:realworld_overhead}
    \vspace{-2em}
\end{figure}

% \vspace{-4em}
\subsection{Q3: Efficiency, Scalability, and Memory Use}
\label{sec:rq3}

The count-sketch encoder adds only $O(d)$ memory and one hash per token on top of E-WL, with no learned model to fit, so the cost of the full embedding pipeline reduces to the cost of E-WL itself. We stress-test E-WL on all 137 Network Repository graphs (Sec. ~\ref{sec:datasets}), running both E-WL and standard WL on each and reporting runtime and memory ratios. All runs use default parameters with the Compressed Sparse Row (CSR) + sparse Coordinate (COO) form stack and adaptive label-hashing parallelism (1--16 workers by graph size). Because standard WL is the extractor underlying Graph2Vec, the E-WL/WL ratio is exactly the overhead our probability-aware features add over the deterministic baseline. \textbf{Runtime overhead:}
Figure~\ref{fig:realworld_overhead}(a) plots the runtime slowdown factor (E-WL time divided by WL time) for each of the 137~graphs against edge count $|E|$.
The rolling median with interquartile range (IQR) band summarizes the distribution.
The median slowdown across all graphs is $\mathbf{1.72\times}$, with 50\% of graphs falling between $1.3\times$ and $2.3\times$.
The overhead is bounded and trends downward at scale: the five largest graphs (each with more than 23M edges) all exhibit slowdowns below $1.9\times$. E-WL replaces per-node sorts with a global sparse group-by over $|E|$ entries (Phase~2) and parallelizes the hashing across up to 16 workers (Phase~5), both of which amortize their cost as $|E|$ grows, dropping the slowdown from ${\sim}3\times$ on small graphs to ${\sim}1.1$--$1.6\times$ on graphs with millions of edges. \textbf{Memory overhead:}
Figure~\ref{fig:realworld_overhead}(b) shows the corresponding memory ratio.
The median memory overhead is $3.6\times$, reflecting the additional storage for edge probabilities and sparse COO mass matrices in Phase~2.
Dense graphs with high average degree (e.g., \textit{ca-hollywood-2009}, 56M edges over 1M nodes) exhibit higher ratios because the COO matrix is proportionally larger. Sparse graphs like \textit{inf-road-usa} (29M edges, 24M nodes, average degree~2.4) remain below $2.5\times$. \textbf{Absolute runtimes:}
E-WL stays practical across the full size range. It processes a $9.4$M-edge mesh (\textit{sc-msdoor}) in $47$~seconds at $1.1\times$ WL, the largest graph (\textit{soc-orkut}, $106$M edges) in $958$~seconds, and a $59$M-node social network (\textit{socfb-uci-uni}) in under $55$~minutes, sizes far beyond the reach of the baselines. The GNNs already require reduced batch sizes to fit GPU memory at $100$K nodes (Sec.~\ref{sec:exp_clustering}), and the sampling and matrix-factorization baselines run three orders of magnitude slower than Sketch-EWL even on $1$K-node graphs (Table~\ref{tab:q3_results}).
A detailed phase-level bottleneck analysis is provided in Appendix \ref{app:rq3_phases}.
\vspace{-0.15cm}
\section{Related Work}
\label{sec:back}
\label{sec:sota}

\textbf{Uncertain graph learning.} Prior work is mostly node-level or task-specific. URGE~\cite{urge},  learns unsupervised node embeddings by factorizing an expected-Jaccard-similarity matrix. DeepURGE~\cite{deepurge} and Dallachiesa et al.~\cite{Dallachiesa2014} likewise operate at the node level, and none yields a whole-graph descriptor. UKGE~\cite{ukge} and BEUrRE~\cite{Beurre} model triple-level confidence in knowledge graphs rather than general uncertain graph topology, while Papapetrou et al.~\cite{papapetrou} and LINC~\cite{LINC} estimate motif statistics by enumeration or sampling, producing hand-crafted counts. \textbf{Whole-graph embeddings for deterministic graphs.} The WL subtree kernel~\cite{wlgraphkernels} compares graphs by the inner product of their WL-label histograms. Graph2Vec~\cite{graph2vec}, the closest deterministic predecessor, learns embeddings over WL subtree tokens with Doc2Vec~\cite{doc2vec}. Deep Graph Kernels~\cite{dgk} learn substructure similarities and Graph2Gauss~\cite{graph2gauss} embeds nodes as Gaussians. All assume deterministic topology, so on an uncertain graph they collapse it to a single deterministic version. Our E-WL feature map (Sec.~\ref{sec:meth}) generalizes this explicit-feature-map tradition to uncertain graphs. \textbf{GNNs and probability-aware WL.} GNNs are widely used for graph-level tasks~\cite{Wu2021}: GIN~\cite{GIN} matches WL's power, DiffPool~\cite{diffpool} adds pooling, and InfoGraph~\cite{infograph} learns unsupervised embeddings by mutual-information maximization. Edge-feature variants (GINE~\cite{Hu*2020Strategies}, PNA~\cite{PNA}, GraphSAGE~\cite{graphsage}, GL2Vec~\cite{gl2vec}) consume edge probabilities as continuous features but \emph{learn} the aggregation with the adjacency fixed, whereas E-WL computes closed-form moments with no training. We target aleatoric edge-existence uncertainty, not the epistemic model uncertainty studied elsewhere~\cite{munikoti2022generalframeworkquantifyingaleatoric,wang2025uncertaintygraphneuralnetworks}. UnG-MoCha~\cite{ung-mocha} is the only neural method targeting uncertain graphs, but is supervised and task-specific. Prior ``probability-aware'' WL variants use probability differently: Wasserstein-WL~\cite{wwl} treats edge weights as averaging coefficients, and Monte-Carlo and color-passing variants randomize isomorphism testing on \emph{ordinary} graphs. None ingests edge-existence probabilities. The appropriate probability-aware baseline is instead our mean-only ablation $\mu$-WL, over which E-WL gains by adding the variance channel (Sec. \ref{sec:meth}). \textbf{Sketching.} Sketch-based node embedders (NetMF and successors~\cite{NetMF,LightNE,NRP,SketchNE}) produce transductive per-node vectors for a single graph. Independently, count-sketch~\cite{charikar2002} and signed feature hashing~\cite{weinberger2009} compress sparse feature maps while preserving inner products. We bring this machinery to whole-graph uncertain embedding.
% \vspace*{-1em}
\section{Conclusions}
\label{sec:conclusion}
We presented Sketch-EWL, the first closed-form, training-free, and inductive framework for embedding entire uncertain graphs. Expected-WL turns edge probabilities into closed-form neighborhood moments, exact under PWS given fixed node labels, which a deterministic linear sketch compresses into a fixed-length vector. Its defining guarantee is that, because the encoder is linear, E-WL's exact-moment and expressiveness properties carry end-to-end to the final embedding, a property no learned encoder provides. Empirically, Sketch-EWL cleanly separates uncertainty-driven graph classes on which probability-blind methods score at chance, and scales to graphs with tens of millions of nodes, far beyond the reach of the GNN and sampling baselines. Across four real brain-connectivity benchmarks, whose edge probabilities come from imaging-derived connection strengths, it attains the highest mean accuracy on every dataset (up to $84.8\%$ accuracy), on par with the strongest trained GNNs, showing that the approach carries over to a real application, not just synthetic data.

\paragraph{Limitations.}
E-WL keeps the first two moments of each label count, so neighbourhoods that agree on them but differ in the third power sum $\sum p^3$ are equated (Prop.~\ref{prop:gauss} bounds this loss). A third channel would cost one more accumulator at the same $O(T|E|)$. The variance channel assumes independent edges: under correlation, $\svl$ is the independent-edge value, and on the brain graphs weak correlation ($r=0.05$) already inflates the true variance by $1.7$--$5.6\times$ (Lemma~\ref{lem:corr}, Table~\ref{tab:copula}), although the embedding itself depends only on the edge marginals. Finally, we found no labelled collection of uncertain graphs for whole-graph tasks outside brain connectivity, whose edge probabilities are connection-strength proxies, so broader real-world
 validation remains open.

\begin{acks}
This work is partially supported by the project RELAX-DN, funded
by the European Union under Horizon Europe 2021-2027 Frame-
work Programme Grant Agreement number 101072456.
\end{acks}

\bibliographystyle{ACM-Reference-Format}
\bibliography{sample-base}

\appendix

\section{Evaluation Metrics and notation}
\label{app:metrics}

We use the following metrics throughout the evaluation. All are standard in the data mining literature and define them here for completeness.

\textbf{Adjusted Rand Index (ARI)}~\cite{Hubert1985}. Measures agreement between predicted clusters and ground-truth classes, adjusted for chance. ARI$=$1.0 indicates perfect agreement, while ARI$=$0.0 corresponds to a random assignment. Negative values indicate worse-than-random clustering.

\textbf{V-measure}~\cite{rosenberg-hirschberg-2007-v}. The harmonic mean of \emph{homogeneity} (each cluster contains only members of a single class) and \emph{completeness} (all members of a class are assigned to the same cluster). A method can achieve high V-measure but lower ARI if it produces pure sub-clusters that split a single class.

\textbf{Macro-F1}. The unweighted average of per-class F1 scores, treating all classes equally regardless of size. F1 for a single class is the harmonic mean of precision and recall.

\textbf{AUC (Area Under the ROC Curve)}. Measures the probability that a randomly chosen positive example is ranked higher than a randomly chosen negative example. AUC$=$1.0 indicates perfect ranking, while AUC$=$0.5 corresponds to random.

\begin{table}[h!]
\caption{Frequently used notation.}
\label{tab:notation}
\centering
\small
\begin{tabular}{cl}
\toprule
\textbf{Symbol} & \textbf{Description} \\
\midrule
$\mathcal{G} = (V, E, p)$ & Uncertain graph \\
$N(v)$ & Neighbors of node $v$: $\{u : \{u,v\} \in E\}$ \\
$p_{uv}$ & Existence probability of edge $\{u,v\}$ \\
$X_{uv}$ & Bernoulli indicator for edge $\{u,v\}$ \\
$G^\omega$ & Possible world (deterministic realization) \\
$\ell^{(t)}(v)$ & Label of node $v$ at WL iteration $t$ \\
\midrule
$\mu_v,\; \sigma^2_v$ & Expected degree and degree variance of $v$ \\
$\bar{\mu}_v$ & Normalized expected degree: $\mu_v / (|V|{-}1)$ \\
$r_v$ & Uncertainty ratio: $\sigma^2_v / (\mu_v + \epsilon)$ \\
$\mu_{v,\ell},\; \sigma^2_{v,\ell}$ & Expected mass and variance of label-$\ell$ neighbors \\
$f_{v,\ell}$ & Label mass fraction: $\mu_{v,\ell} / (\mu_v + \epsilon)$ \\
$r_{v,\ell}$ & Label uncertainty ratio: $\sigma^2_{v,\ell} / (\mu_{v,\ell} + \epsilon)$ \\
$x^{\mathrm{bin}}$ & Discretized (binned) version of quantity $x$ \\
\midrule
$T$ & Number of WL refinement iterations \\
$N_{\mathit{bin}}$ & Number of discretization bins \\
$\mathcal{B}$ & Set of quantization thresholds \\
$d$ & Embedding dimension \\
$\mathcal{M}(G)$ & Token multiset for graph $G$ \\
$c(G)$ & Token-count vector ($c_t(G)$: mult.\ of token $t$) \\
$\mathcal{T}$ & Token set (distinct E-WL labels) \\
$K(\cdot,\cdot)$ & E-WL token kernel $\langle c(G),c(G')\rangle$ \\
$\tilde{\phi}(G)$ & Count-sketch embedding in $\mathbb{R}^d$ \\
$h,\,s$ & Bucket and sign hashes for the sketch \\
$C^\omega_{v,\ell}$ & Random label-$\ell$ neighbor count in world $\omega$ \\
\bottomrule
\end{tabular}
\end{table}

\section{Sketch-EWL sensitivity analysis}
\label{sec:rq2}

\begin{figure}[tb!]
    \centering
    \includegraphics[width=\columnwidth]{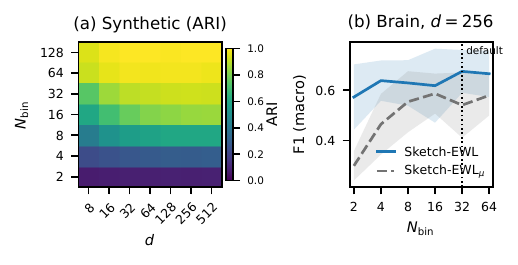}
    \caption{\textbf{Hyperparameter sensitivity of Sketch-EWL.}
    \textit{(a)} On a controlled clustering benchmark where classes differ
    \emph{only} in edge-existence variance, ARI increases steadily with bin
    resolution $N_{\mathrm{bin}}$ and sketch width $d$: both knobs are meaningful
    and trade off along a clear frontier.
    \textit{(b)} On real brain classification (mean\,$\pm$\,std over D1--D4 at
    $d{=}256$), Sketch-EWL (solid) exceeds the mean-only ablation
    Sketch-EWL$_\mu$ (dashed) at every $N_{\mathrm{bin}}$, with the gap largest at
    coarse resolution. Performance is stable around the a-priori default
    $N_{\mathrm{bin}}{=}32$ (dotted). Metrics differ by task (clustering ARI /
    classification F1) while the two knobs are identical.}
    \label{fig:sensitivity}
  \end{figure}

Sketch-EWL is deterministic, so we sweep both knobs on a full grid. The only
  stochasticity is the downstream evaluator. On a controlled benchmark whose
  classes differ solely in edge variance, ARI rises
  smoothly with $N_{\mathrm{bin}}$ (resolution of the possible-world variance) and
  $d$ (sketch capacity), confirming that both parameters are meaningful
  (Fig.~\ref{fig:sensitivity}a). On the four real brain datasets the surface is far
  flatter: Sketch-EWL stays within a narrow band across the grid and the fixed
  default ($N_{\mathrm{bin}}{=}32$, $d{=}256$, $T{=}1$), chosen \emph{a priori} and
  not tuned per dataset, lies on that plateau. The second moment remains beneficial
  on real data. Averaged over D1-D4, Sketch-EWL exceeds the mean-only ablation at every
  $N_{\mathrm{bin}}$ (Fig.~\ref{fig:sensitivity}b), with the gap largest at coarse resolution and reaching up to $0.24$ macro-F1 on individual datasets at the default $N_{\mathrm{bin}}{=}32$.

\paragraph{Graph size.}
The brain graphs have 234--463 nodes, far fewer than the 10K--100K of Table~\ref{tab:clustering}. To check that the variance channel still matters at this scale, we regenerate both benchmarks at 200 and 500 nodes and compare the three sketch variants (Table~\ref{tab:small}). The probability-blind Sketch-WL stays at chance on Unc\_Patterns, and the variance channel improves on the mean-only ablation in all four cells, most at 200 nodes ($+0.34$ ARI on Unc\_Patterns, $+0.27$ on Struct\_Prob).

\begin{table}[tb!]
\centering
\caption{Variance-channel ablation at brain-like sizes: clustering ARI (mean $\pm$ std over 5 seeds) at 200 and 500 nodes per graph, 50 graphs per class, Table~\ref{tab:clustering} protocol. \textbf{Bold}: best.}
\label{tab:small}
\footnotesize
\setlength{\tabcolsep}{3pt}
\begin{tabular}{lcccc}
\toprule
& \multicolumn{2}{c}{\textbf{Unc\_Patterns}} & \multicolumn{2}{c}{\textbf{Struct\_Prob}} \\
\cmidrule(lr){2-3} \cmidrule(lr){4-5}
\textbf{Method} & \textbf{200} & \textbf{500} & \textbf{200} & \textbf{500} \\
\midrule
Sketch-WL        & $-$.014 $\pm$ .002 & $-$.013 $\pm$ .002 & 0.197 $\pm$ .002 & 0.197 $\pm$ .003 \\
Sketch-EWL$_\mu$ & 0.355 $\pm$ .082 & 0.671 $\pm$ .013 & 0.478 $\pm$ .015 & 0.614 $\pm$ .013 \\
Sketch-EWL       & \textbf{0.691 $\pm$ .048} & \textbf{0.743 $\pm$ .015} & \textbf{0.747 $\pm$ .020} & \textbf{0.781 $\pm$ .009} \\
\bottomrule
\end{tabular}
\end{table}

\paragraph{Edge threshold.}
All brain graphs drop edges with $p<\tau$ for every method, with $\tau{=}0.2$ fixed in preprocessing (Table~\ref{tab:datasets}). Table~\ref{tab:threshold} repeats the WL-based rows of Table~\ref{tab:brain_class} at $\tau\in\{0,0.1,0.3\}$ on the same folds. For every $\tau\ge0.1$, Sketch-EWL is above the probability-blind Sketch-WL in all $24$ dataset$\times$metric cells and above its mean-only ablation in $23$. The exception is D4 AUC at $\tau{=}0.2$. At $\tau{=}0.1$, Graph2Vec is
level with Sketch-EWL on D1 and in D2 accuracy (differences at most $0.013$, $p>0.8$). On D4, whose structural graphs lose under $6\%$ of their edges between $\tau{=}0$ and $0.3$, Sketch-EWL stays at $0.63$--$0.66$ accuracy, while the mean-only ablation ranges from $0.47$ to $0.62$ and peaks at $\tau{=}0.2$. The default is not the best threshold for Sketch-EWL on D2--D4. Without a threshold ($\tau{=}0$) the functional graphs are complete, so their topology carries no signal and Sketch-WL is at chance (AUC $0.500$ on D1--D3). There, Sketch-EWL trails its mean-only ablation on D1 and D2 and is at chance on D1, though neither gap is significant. On D3 and D4 it stays ahead of the ablation.

\begin{table}[tb!]
\centering
\caption{Edge threshold $\tau$: accuracy / AUC (mean over the $50$ folds of Table~\ref{tab:brain_class}) of the WL-based methods; $\tau{=}0.2$ is Table~\ref{tab:brain_class}. \textbf{Bold}: best of the four per dataset, $\tau$ and metric. At $\tau
{=}0$ the functional graphs D1--D3 are complete.}
\label{tab:threshold}
\footnotesize
\setlength{\tabcolsep}{3pt}
\begin{tabular}{@{}llcccc@{}}
\toprule
 & \textbf{Method} & $\tau{=}0$ & $\tau{=}0.1$ & $\tau{=}0.2$ & $\tau{=}0.3$ \\
\midrule
    \multirow{4}{*}{D1} & Graph2Vec & .473/.488 & \textbf{.682}/\textbf{.723} & .607/.669 & .675/.771\\
     & Sketch-WL & .482/.500 & .569/.559 & .539/.593 & .641/.741\\
     & Sketch-EWL$_\mu$ & \textbf{.547}/\textbf{.608} & .474/.506 & .517/.516 & .640/.656\\
     & Sketch-EWL & .474/.484 & .671/.718 & \textbf{.777}/\textbf{.860} & \textbf{.730}/\textbf{.831}\\
    \midrule
    \multirow{4}{*}{D2} & Graph2Vec & .489/.482 & \textbf{.822}/.867 & .791/.870 & .743/.859\\
     & Sketch-WL & .456/.500 & .686/.826 & .735/.800 & .774/.849\\
     & Sketch-EWL$_\mu$ & \textbf{.780}/\textbf{.894} & .776/.855 & .760/.847 & .772/.829\\
     & Sketch-EWL & .734/.860 & .808/\textbf{.918} & \textbf{.848}/\textbf{.941} & \textbf{.863}/\textbf{.951}\\
    \midrule
    \multirow{4}{*}{D3} & Graph2Vec & .509/.505 & .492/.546 & .518/.543 & .498/.513\\
     & Sketch-WL & .464/.500 & .576/.633 & .562/.587 & .613/.663\\
     & Sketch-EWL$_\mu$ & .593/.649 & .638/.681 & .490/.488 & .504/.529\\
     & Sketch-EWL & \textbf{.618}/\textbf{.654} & \textbf{.679}/\textbf{.758} & \textbf{.640}/\textbf{.665} & \textbf{.625}/\textbf{.693}\\
    \midrule
    \multirow{4}{*}{D4} & Graph2Vec & .536/.605 & .525/.596 & .512/.567 & .571/.598\\
     & Sketch-WL & .512/.527 & .441/.437 & .470/.466 & .547/.609\\
     & Sketch-EWL$_\mu$ & .486/.494 & .473/.454 & .624/\textbf{.659} & .499/.509\\
     & Sketch-EWL & \textbf{.659}/\textbf{.703} & \textbf{.649}/\textbf{.697} & \textbf{.631}/.634 & \textbf{.661}/\textbf{.705}\\
\bottomrule
\end{tabular}
\end{table}

\section{Proofs of Theoretical Results}
\label{app:hierarchy}

The main paper (Sec. ~\ref{sec:meth}) states and motivates the theorems on E-WL's discriminative power and on end-to-end preservation under sketching. This appendix provides the full proofs and supporting constructions.

\subsection{Moment Alignment (Theorem~\ref{thm:moments})}

\paragraph{Proof of Theorem~\ref{thm:moments} (First Moment Alignment).}
By linearity of expectation:
$\mathbb{E}[C^{\omega}_{v,\ell}] = \sum_{u\in S_{v,\ell}^{(t)}} \mathbb{E}[X_{uv}] = \sum_{u\in S_{v,\ell}^{(t)}} p_{uv}$,
which is exactly $\mu_{v,\ell}$ as computed in Eq.~\ref{eq:label_stats}. Linearity of expectation holds regardless of whether the $\{X_{uv}\}$ are independent, so this result extends to correlated edges without modification. The only iteration-dependent quantity is $S_{v,\ell}^{(t)}$, determined by the label assignments $\ell^{(t-1)}$. Probabilities $p_{uv}$ are properties of $\mathcal{G}$ and do not change across iterations. \hfill $\square$

\paragraph{Proof of Theorem~\ref{thm:moments} (Second Moment Alignment).}
Mutual independence of $X_{uv}$ implies pairwise uncorrelation: $\mathrm{Cov}(X_{uv}, X_{wv}) = 0$ for all $u \neq w$. By variance additivity:
$\mathrm{Var}[C^\omega_{v,\ell}] = \sum_{u \in S_{v,\ell}^{(t)}} \mathrm{Var}[X_{uv}] = \sum_{u \in S_{v,\ell}^{(t)}} p_{uv}(1-p_{uv})$,
which is $\sigma^2_{v,\ell}$ from Eq.~\ref{eq:label_stats}. When edges sharing node $v$ are positively correlated, $\mathrm{Cov}(X_{uv}, X_{wv}) > 0$ terms are omitted, so Eq.~\ref{eq:label_stats} underestimates the true variance. \hfill $\square$

\paragraph{Proof of Lemma~\ref{lem:corr} (Variance under correlated edges).}
Write $X_u=X_{uv}$, so that $\Var[X_u]=\sigma_u^2$ and $\Var[\Cvl]=\sum_{u,w\in\Svl}\Cov(X_u,X_w)$. By Cauchy--Schwarz, $|\Cov(X_u,X_w)|\le\sigma_u\sigma_w$, hence $\Var[\Cvl]\le\sum_{u,w}\sigma_u\sigma_w=\bigl(\sum_
u\sigma_u\bigr)^2$. Cauchy--Schwarz once more, $\bigl(\sum_u 1\cdot\sigma_u\bigr)^2\le\bigl(\sum_u 1^2\bigr)\bigl(\sum_u\sigma_u^2\bigr)$, gives $\bigl(\sum_u\sigma_u\bigr)^2\le|\Svl|\sum_u\sigma_u^2=|\Svl|\,\svl$. If all co
variances are non-negative, dropping the off-diagonal terms gives $\Var[\Cvl]\ge\sum_u\sigma_u^2=\svl$. For tightness, independent edges give $\Var[\Cvl]=\svl$. If all edges share one probability $p$ and coincide ($X_u=X_w$
almost surely), then $\Cvl=|\Svl|\,X_u$ and $\Var[\Cvl]=|\Svl|^2p(1-p)=\bigl(\sum_u\sigma_u\bigr)^2=|\Svl|\,\svl$. \hfill $\square$

\paragraph{Sensitivity on the brain graphs.}
Lemma~\ref{lem:corr} bounds the gap between $\svl$ and the true variance but does not say how large it is in practice. We measure it on the brain graphs of Sec.~\ref{sec:exp_classification} under a Gaussian-copula model in which edges sharing a node are correlated: $Z_{uv}=\sqrt{r}\,(W_u+W_v)+\sqrt{1-2r}\,\varepsilon_{uv}$ and $X_{uv}=\ind[Z_{uv}<\Phi^{-1}(p_{uv})]$, where $W$ (one per node) and $\varepsilon$ (one per edge) are independent standard normals. Each $X_{uv}$ keeps its marginal $p_{uv}$, so the E-WL embedding is unchanged, and two edges sharing a node have latent correlation $r\in[0,\tfrac12]$. For each node $v$ we estimate the true variance of
 its degree from $2{,}000$ sampled worlds and divide it by $\sigma_v^2$, on $10$ graphs per dataset (Table~\ref{tab:copula}). The full neighbourhood is the largest label class and so has the most correlated edge pairs. We expect smaller label classes to be less inflated. Even weak correlation inflates the variance well beyond $\sigma_v^2$ on the functional graphs ($4$--$6\times$ at $r=0.05$): the excess $\Var[\deg(v)]-\sigma_v^2$ is a sum over
all pairs of edges at $v$, so it grows quickly with the degree. The inflation is much smaller on the structural graph D4, whose mean degree is $29$ against $106$--$158$ on the functional graphs. For every $r>0$ the estimates respect the bounds of Lemma~\ref{lem:corr} up to Monte-Carlo noise: no node exceeds $(\sum_u\sigma_u)^2$, and a single node (in one D4 graph at $r=0.25$) falls more than $3\%$ below $\sigma_v^2$. Under correlated edges, $\svl$ should therefore be read as the independent-edge value, not as the true variance.

\begin{table}[h!]
\centering
\caption{True degree variance relative to E-WL's $\sigma_v^2$ on the brain graphs, under the Gaussian copula with latent correlation $r$ between edges sharing a node: median over nodes of $\Var[\deg(v)]/\sigma_v^2$, averaged
 over $10$ graphs per dataset ($2{,}000$ sampled worlds). $r=0$ is the independent case.}
\label{tab:copula}
\begin{tabular}{lccccc}
\toprule
\textbf{Dataset} & $r=0$ & $0.05$ & $0.10$ & $0.25$ & $0.50$ \\
\midrule
D1 (FC) & 1.00 & 5.6 & 10.4 & 24.8 & 50.9 \\
D2 (FC) & 1.00 & 4.6 & 8.2 & 19.4 & 39.7 \\
D3 (FC) & 1.00 & 4.1 & 7.3 & 17.0 & 34.2 \\
D4 (SC) & 1.00 & 1.7 & 2.5 & 4.7 & 8.6 \\
\bottomrule
\end{tabular}
\end{table}

\subsection{Expressiveness: Topology-Blindness and Variance Refinement}

We say that two uncertain graphs are \emph{$X$-equivalent}, $G_1 \equiv_X G_2$, if scheme $X \in \{\text{WL},\,\mu,\,\text{E}\}$ produces identical token multisets on both at every iteration. The schemes are:

\textbf{Standard WL.}
Treats every edge as deterministically present (ignoring $p$): integer-degree initialization, refinement by hashing the neighbor-label multiset.

\textbf{$\mu$-WL.}
Keeps only first-moment information: base label $\bar{\mu}_v = \mu_v/(|V|-1)$ (no $r_v$). At $t \geq 1$, only $f_{v,\ell} = \mu_{v,\ell}/(\mu_v + \epsilon)$ per neighbor-label class~$\ell$. This is $\text{Sketch-EWL}_\mu$.

\textbf{E-WL.}
The full Expected-WL of Sec. ~\ref{sec:meth}, additionally using $r_v$ and $r_{v,\ell}$.

\paragraph{Proof of Theorem~\ref{thm:topo} (Topology-blindness).}
Standard WL labels depend on the topology $(V,E)$ alone, so any two graphs with the same edge set are WL-equivalent at every iteration. For the separation, take $V=\{u,v\}$, $E=\{\{u,v\}\}$, with $p=0.3$ in $G_1$ and $p=0.7$ in $G_2$: then $\bar{\mu}_u = 0.3 \neq 0.7$, so $\mu$-WL (and E-WL) assign different base labels. \hfill $\square$

\smallskip
\noindent\emph{Remark (why this is stated on the same-topology class).}
$\mu$-WL does \emph{not} refine standard WL: expected mass does not determine integer degree. For instance, the neighbor-probability multisets $\{1/6,1/6,2/3\}$ and $\{1/2,1/2\}$ both give $(\mu,\sigma^2,r) = (1,\,1/2,\,1/2)$, hence identical $\mu$-WL \emph{and} E-WL base labels, yet degrees $3$ vs.\ $2$, which WL distinguishes. So WL and $\mu$-WL/E-WL are \emph{incomparable}, not nested. Theorem~\ref{thm:topo} restricts to the same-topology class, where we can prove it.

\paragraph{Proof of Proposition~\ref{prop:subsume} (Variance refines mean, continuous statistics).}
\noindent\emph{Inclusion} ($\equiv_{\text{E}} \subseteq \equiv_\mu$). We exhibit a function $g_t$ with $\ell^{(t)}_\mu(v) = g_t\!\big(\ell^{(t)}_{\text{E}}(v)\big)$ for every node and graph, by induction on $t$. \emph{Base:} $\ell^{(0)}_{\text{E}}(v) = (\bar{\mu}_v, r_v)$ and $\ell^{(0)}_\mu(v) = (\bar{\mu}_v)$. Take $g_0$ the first-coordinate projection. \emph{Step:} assume $\ell^{(t)}_\mu = g_t \circ \ell^{(t)}_{\text{E}}$. For any $\mu$-class $L_\mu$ at $v$, the classes merged into it are exactly the E-classes $L_E$ with $g_t(L_E) = L_\mu$, so $\mu_{v,L_\mu} = \sum_{L_E : g_t(L_E)=L_\mu} \mu_{v,L_E}$ and, dividing by $\mu_v + \epsilon$, $f^\mu_{v,L_\mu} = \sum_{L_E : g_t(L_E)=L_\mu} f_{v,L_E}$. The right-hand side is a function of the $(L_E, f_{v,L_E})$ pairs inside $\ell^{(t+1)}_{\text{E}}(v)$ and the fixed $g_t$. With $\ell^{(t)}_\mu(v) = g_t(\ell^{(t)}_{\text{E}}(v))$ this writes $\ell^{(t+1)}_\mu(v)$ as a function of $\ell^{(t+1)}_{\text{E}}(v)$, defining $g_{t+1}$. \emph{Crucially}, the identity $f^\mu = \sum f_E$ is exact only for the continuous statistics. It fails under binning (see the non-monotonicity below), so the inclusion is a continuous-level statement.

\smallskip
\noindent\emph{Strictness} ($\equiv_{\text{E}} \subsetneq \equiv_\mu$). Fix $p_0 \in (0,1)$, $\delta \in (0,p_0)$, and the $4$-cycle $C_4$ with edges $\{v_i, v_{(i \bmod 4)+1}\}$. Let $G_1$ have all four edges at $p_0$, and $G_2$ alternate $p_0{+}\delta,\, p_0{-}\delta$ (each node incident to one of each). Every node has expected degree $2p_0$, so $\bar{\mu}_v = 2p_0/3$ everywhere. An induction (if all nodes share label $\alpha_{t-1}$ then each sees aggregated mass $2p_0$, giving identical $f = 2p_0/(2p_0+\epsilon)$) yields $G_1 \equiv_\mu G_2$ at every iteration. But the degree variances are
\begin{align*}
\sigma^2_v(G_1) &= 2\,p_0(1-p_0), \\
\sigma^2_v(G_2) &= (p_0{+}\delta)(1{-}p_0{-}\delta) + (p_0{-}\delta)(1{-}p_0{+}\delta) = 2\,p_0(1-p_0) - 2\delta^2,
\end{align*}
so the uncertainty ratios $r_v(G_1) = 2p_0(1{-}p_0)/(2p_0{+}\epsilon)$ and $r_v(G_2) = (2p_0(1{-}p_0)-2\delta^2)/(2p_0{+}\epsilon)$ differ. E-WL separates the pair at iteration~$0$, so $G_1 \not\equiv_{\text{E}} G_2$. \hfill $\square$

\subsection{Persistence Under Quantization}
\label{app:quant}
One might worry that the continuous separation vanishes once we bin the 
statistics into $N_{bin}$ discrete buckets. It does not.

\paragraph{Proof of Theorem~\ref{thm:quant} (Quantized strictness).}
We use the $C_4$ construction from Proposition~\ref{prop:subsume} (see the strictness part of previous proof) with 
$p_0 = 1/2$ and a choice of $\delta \in (0, 1/2)$ specified below.

Both graphs satisfy $\bar{\mu}_v = 2p_0/3 = 1/3$ at every node, so the 
inductive argument from Proposition~\ref{prop:subsume} carries over 
verbatim: $\mu$-WL labels are identical at every iteration, independent 
of binning.

The E-WL uncertainty ratios are
\[
r_v(G_1) = \frac{2p_0(1-p_0)}{2p_0 + \epsilon} = \frac{1/2}{1+\epsilon},
\]
\[
r_v(G_2) = \frac{2p_0(1-p_0) - 2\delta^2}{2p_0 + \epsilon} 
        = \frac{1/2 - 2\delta^2}{1+\epsilon}.
\]
Both lie in $[0, 1]$, and as $\delta$ ranges over $(0, 1/2)$ the value 
$r_v(G_2)$ sweeps continuously from $r_v(G_1)$ down to $0$.

Let $B = \{b_1, \ldots, b_{N_{bin}-1}\}$ be the uniform bin boundaries 
on $[0,1]$, i.e., $b_k = k/N_{bin}$. Since $r_v(G_1) \in (0, 1/2] 
\subseteq (0, 1)$, there exists $b_k \in B$ strictly below $r_v(G_1)$ 
(e.g., $b_1 = 1/N_{bin} \leq 1/2 \leq r_v(G_1)$, with strict inequality 
when $N_{bin} \geq 3$. For $N_{bin}=2$ the single bin boundary is 
$b_1 = 1/2$, and we offset $p_0$ slightly, see below). Choose $\delta$ 
so that $r_v(G_2) < b_k < r_v(G_1)$. This is possible because $r_v(G_2)$ 
is continuous in $\delta$ and attains values arbitrarily close to $0$ 
as $\delta$ reaches 1/2 ($\uparrow 1/2$).

For the boundary case $N_{bin} = 2$: take $p_0 = 2/5$ and $\delta = 3/10$. 
Then $G_2$ has edge probabilities $7/10$ and $1/10$, both in $[0,1]$, and
\[
r_v(G_1) = \frac{2 \cdot 2/5 \cdot 3/5}{4/5 + \epsilon} = \frac{12/25}{4/5} 
         = \frac{3}{5},
\]
\[
r_v(G_2) = \frac{12/25 - 2 \cdot 9/100}{4/5} = \frac{15/50}{4/5} 
         = \frac{3}{8}.
\]
With the single bin boundary at $1/2$, $r_v(G_1) = 3/5 > 1/2 > 3/8 = r_v(G_2)$, 
so the two values land in different bins and E-WL assigns different base 
labels.

\textbf{Persistence.}
Since E-WL accumulates tokens across all iterations into $\mathcal{M}(G)$,
and the iteration-$0$ tokens already differ, the graph-level multisets
differ regardless of what happens at later iterations. \hfill $\square$

\paragraph{Non-monotonicity of binning.}
The converse direction also occurs, so neither binned scheme refines the other (in contrast to the continuous inclusion of Proposition~\ref{prop:subsume}). Take $N_{bin}=10$ (uniform bins of width $1/10$) and a node whose neighbors fall, under E-WL, into two label classes that $\mu$-WL merges into one (E-WL labels refine $\mu$-WL labels at the previous layer). Suppose the two E-classes carry continuous mass-fractions $(0.24, 0.24)$ at node $v$ and $(0.26, 0.26)$ at node $v'$. E-WL bins each fraction \emph{individually}: $0.24$ and $0.26$ both lie in bin~$2$ ($[0.2, 0.3)$), so $v$ and $v'$ receive identical binned E-WL contributions. $\mu$-WL first \emph{sums} the merged class, $0.24{+}0.24 = 0.48$ vs.\ $0.26{+}0.26 = 0.52$, then bins: $0.48 \in$ bin~$4$ but $0.52 \in$ bin~$5$, so the binned $\mu$-WL labels differ. Hence binned E-WL merges what binned $\mu$-WL separates: binning does not commute with the class-merging sum, so the continuous inclusion $\equiv_{\text{E}} \subseteq \equiv_\mu$ does not survive quantization. This non-monotonicity is exactly why a finer scheme ($\text{Sketch-EWL}_\mu$) can underperform a coarser one (Graph2Vec) on some tasks, as observed in Sec. \ref{sec:exp_classification}.

\paragraph{Proof of Proposition~\ref{prop:resolution} (Resolution limit).}
The first part is immediate from bin width arithmetic. For the second, 
take the $C_4$ construction with $p_0 = 1/2$ and $\delta = 1/(4N_{bin})$. 
The gap is
\[
\Delta r = \frac{2\delta^2}{2p_0+\epsilon} 
        \approx \frac{1}{8 N_{bin}^2} \ll \frac{1}{N_{bin}},
\]
so both $r$-values land in the same bin. Yet the possible-world 
distributions differ: the degree variance is $2p_0(1-p_0) = 1/2$ in 
$G_1$ versus $1/2 - 2\delta^2$ in $G_2$. \hfill $\square$

\smallskip
As $N_{bin} \to \infty$ the resolution limit vanishes and quantized E-WL 
converges to the continuous version. This explains the $N_{bin}$ 
sensitivity observed in Appendix~\ref{sec:rq2}: coarser
bins collapse subtle distributional differences, while finer bins
preserve more signal but risk a proliferation of rare tokens.

\subsection{What the Variance Channel Encodes}
\label{app:power}
The expressiveness results tell us that variance increases token-level distinguishing power. We now pin down \emph{what} the variance channel captures algebraically, and then confirm that the resulting separations reflect genuine distributional differences under PWS.

\paragraph{Power Sum Characterization.} For each label class, the \ewl{} label encodes the first two power sums $S_1=\sum p_{uv}$, $S_2=\sum p_{uv}^2$ (via $S_2=\mvl-\svl$). $\mu$-WL encodes only $S_1$. 

\emph{Proof.}
At every iteration $t$, the E-WL label of node $v$ encodes the first two power sums
\[
(S_1,\, S_2) = \Bigl(\sum_{u \in S_{v,\ell}} p_{uv},\;\;\sum_{u \in S_{v,\ell}} p_{uv}^2\Bigr)
\]
of edge probabilities within each neighbor-label class~$\ell$, while $\mu$-WL encodes only $S_1$.

\smallskip
\noindent\textit{Proof.}
By expanding $p(1{-}p) = p - p^2$ we get
\[
\sigma^2_{v,\ell} = \sum_{u \in S_{v,\ell}} p_{uv}(1 - p_{uv}) = S_1 - S_2,
\]
so $S_2 = \mu_{v,\ell} - \sigma^2_{v,\ell}$.
The normalized quantities that E-WL actually bins are $(f_{v,\ell},\,r_{v,\ell})$. These are invertible given $\mu_v$:
\[
S_1 = f_{v,\ell}\cdot(\mu_v + \epsilon), \qquad S_2 = S_1\,(1 - r_{v,\ell}).
\]
The first equation reverses the normalization. For the second, substitute $r_{v,\ell} = \sigma^2_{v,\ell}/(\mu_{v,\ell}+\epsilon) = (S_1 - S_2)/(S_1 + \epsilon)$, multiply through by $(S_1 + \epsilon)$, and solve for $S_2$. The $\epsilon$ correction is $O(10^{-12})$.

So from $(f_{v,\ell},\,r_{v,\ell})$, one recovers both $S_1$ and $S_2$ (up to binning resolution), while $\mu$-WL, which stores only $f_{v,\ell}$, sees only $S_1$. \hfill $\square$

\smallskip
In other words, E-WL implicitly recovers $\sum p_i^2$, the sum of squared edge probabilities in each label class, as a by-product of the variance it already computes. Two neighborhoods with the same expected mass but different probability spreads (e.g., a few high-probability edges vs.\ many low-probability ones) yield the same $S_1$ but different $S_2$, and E-WL distinguishes them while $\mu$-WL cannot.

\paragraph{Distributional faithfulness.}
  \emph{If $\ewl(\G_1)\neq\ewl(\G_2)$, then \\ $\Pr_{\G_1}\neq\Pr_{\G_2}$.}

  \smallskip
  \noindent\textit{Proof.}
  On a shared skeleton $(V,E)$ with independent edges, the possible-world semantics
  factorize over its edge marginals, \\
  $\Pr_{\mathcal{G}}=\prod_{\{u,v\}\in E}\mathrm{Bernoulli}(p_{uv})$,
  so $\Pr_{\mathcal{G}}$ and the probability map $p$ determine each other (the
  marginals of $\Pr_{\mathcal{G}}$ recover $p_{uv}$). Since E-WL is a deterministic
  function of $(V,E,p)$, we have 
  $\Pr_{\G_1}=\Pr_{\G_2}\Rightarrow p_1=p_2\Rightarrow \ewl(\G_1)=\ewl(\G_2)$.
  Equivalently, differing E-WL outputs force differing distributions. \hfill$\square$

  \smallskip
  \noindent\textit{Remark.}
  The separation need not arise from differing means: the statement applies verbatim
  when $\G_1\equiv_\mu\G_2$. Hence whenever E-WL distinguishes two graphs that
  $\mu$-WL identifies, it certifies a genuinely different possible-world
  distribution---information the mean-only scheme cannot see.

  \smallskip
  For the $C_4$ construction we can quantify this gap. The per-node degree
  distribution is supported on $\{0,1,2\}$. Writing $(a,b)$ for the two incident
  edge probabilities, its pmf is
  $\bigl((1{-}a)(1{-}b),\;a(1{-}b)+(1{-}a)b,\;ab\bigr)$.
  Taking $(a,b)=(p_0,p_0)$ for $\G_1$ and $(a,b)=(p_0{+}\delta,$ \\$\,p_0{-}\delta)$ for
  $\G_2$ gives
  \[
  d_{\mathrm{TV}}\!\bigl(D_{\G_1}(v),\,D_{\G_2}(v)\bigr)=2\delta^2,
  \]
  exactly the quantity captured by $r_v$ and missed by $\mu$-WL.

\subsection{Approximation Quality}

The preceding results concern exact separation. We now bound how well the two-moment summary approximates the full label-count distribution.

\begin{proposition}[Gaussian surrogate]\label{prop:gauss}
For any $(v,\ell,t)$ with $\sigma_{v,\ell} > 0$,
\begin{equation*}
  \sup_x \left| \Pr[C^\omega_{v,\ell} \leq x] - \Phi\!\left(\tfrac{x-\mu_{v,\ell}}{\sigma_{v,\ell}}\right) \right|
  \leq \frac{0.56}{\sigma_{v,\ell}}.
\end{equation*}
Consequently, two uncertain graphs that agree on $(\mu_{v,\ell}, \sigma^2_{v,\ell})$ have label-count CDFs within Kolmogorov distance $1.12/\sigma_{v,\ell}$ of each other.
\end{proposition}

\begin{proof}[Proof sketch]
The Berry--Esseen theorem for independent Ber-noullis ~\cite{Shevtsova} gives the first inequality, since the centered third absolute moment of each summand $X_{uv}$ satisfies $\mathbb{E}|X_{uv} - p_{uv}|^3 \leq p_{uv}(1-p_{uv}) = \mathrm{Var}[X_{uv}]$, so $\sum \mathbb{E}|X_{uv} - p_{uv}|^3 \leq \sigma^2_{v,\ell}$ and the Berry--Esseen bound yields $0.56 \cdot \sigma^2_{v,\ell} / \sigma^3_{v,\ell} = 0.56/\sigma_{v,\ell}$. The second claim follows by the triangle inequality through the common Gaussian surrogate.
\end{proof}

Proposition~\ref{prop:gauss} makes E-WL's failure mode precise in the diffuse regime: when $\sigma_{v,\ell}$ is large (many moderate-probability edges), E-WL can only confuse graphs whose PWS label-count CDFs are within $O(1/\sigma_{v,\ell})$ of each other everywhere. As $\sigma_{v,\ell}\to 0$ this bound is vacuous, but the two-moment summary is then faithful for a complementary reason: the label count concentrates at its mean, $\mathbb{E}\lvert C^\omega_{v,\ell}-\mu_{v,\ell}\rvert\le\sigma_{v,\ell}$ by Jensen's inequality, so two graphs agreeing on $(\mu_{v,\ell},\sigma^2_{v,\ell})$ have label-count laws within Wasserstein-1 distance $2\sigma_{v,\ell}$ of each other. The pair thus controls the distribution in both regimes (in Kolmogorov distance when $\sigma_{v,\ell}$ is large, in Wasserstein distance when it is small). The residual beyond the Gaussian surrogate is controlled by the third absolute central moment $\sum_u p_{uv}(1-p_{uv})\bigl((1-p_{uv})^2+p_{uv}^2\bigr)$, which given $(S_1,S_2)$ is determined by the third power sum $\sum_u p_{uv}^3$, the first quantity beyond $(\mu,\sigma^2)$ that E-WL does not encode.

\subsection{End-to-End Preservation under Sketching (Sec. \ref{sub:sketch})}
\label{app:sketch}

Recall $c(G) \in \mathbb{Z}_{\ge 0}^{\mathcal{T}}$ is the token-count vector, $K(G,G') = \langle c(G), c(G') \rangle$ the E-WL kernel, and $\tilde\phi(G) = S\,c(G)$ the count-sketch with $S_{j,t} = s(t)\,\mathbf{1}[h(t){=}j]$. The sign function $s$ and hash $h$ satisfy the standard limited-independence assumptions of count-sketch analysis, realized in practice by a single seeded hash over the token set: (A1)~$s$ is four-wise independent with $\mathbb{E}[s(t)]=0$ and $s(t)^2=1$, (A2)~$h$ is pairwise independent, uniform on $[d]$, (A3)~$h$ and $s$ are independent ($h\perp s$).

\paragraph{Proof of Lemma~\ref{lem:iso} (Expected isometry).}
Writing $x = c(G)$, $y = c(G')$,
\[
\langle Sx, Sy \rangle = \sum_{j} \Big(\!\!\sum_{t:h(t)=j}\!\! s(t)x_t\Big)\Big(\!\!\sum_{u:h(u)=j}\!\! s(u)y_u\Big) =
\]
\[
\sum_t x_t y_t + \underbrace{\sum_{t \neq u} s(t)s(u)\,x_t y_u\,\mathbf{1}[h(t){=}h(u)]}_{Z},
\]
using $s(t)^2 = 1$. By (A1) and (A3), $\mathbb{E}[s(t)s(u)] = 0$ for $t \neq u$, so $\mathbb{E}[Z] = 0$ and $\mathbb{E}\langle Sx, Sy \rangle = \langle x, y \rangle = K(G,G')$. Setting $y = x$ gives $\mathbb{E}\lVert\tilde\phi(G)\rVert^2 = \lVert c(G)\rVert^2$. Linearity of $S$ gives $\mathbb{E}\lVert S(x{-}y)\rVert^2 = \lVert x - y\rVert^2$. \hfill $\square$

\paragraph{Sketch Variance.} \emph{Proof.}
$\mathrm{Var}\langle Sx, Sy \rangle = \mathbb{E}[Z^2]$. Expanding $Z^2$ and taking $\mathbb{E}_s$ first, four-wise independence of $s$ leaves only the index pairings $\{t,u\} = \{t',u'\}$ (two cases, both giving a product of squares $=1$), with $\mathbb{E}_h \mathbf{1}[h(t){=}h(u)] = 1/d$ for $t \neq u$ (pairwise independence),
\[
\mathbb{E}[Z^2] = \tfrac1d \sum_{t \neq u}\big(x_t^2 y_u^2 + x_t y_t\, x_u y_u\big) = \tfrac1d\Big(\lVert x\rVert^2\lVert y\rVert^2 + \langle x,y\rangle^2 - 2\textstyle\sum_t x_t^2 y_t^2\Big),
\]
which is the stated equality. Dropping the non-negative last term gives the bound. \hfill $\square$

\begin{theorem}[Uniform preservation, full statement of the main-text remark in Sec. \ref{sub:sketch}]\label{thm:uniform}
For a collection $\{G_1,\dots,G_N\}$ and $\varepsilon,\delta \in (0,1)$, using $L = \lceil 8\ln(2N^2/\delta)\rceil$ independent count-sketches of width $w = \lceil 12/\varepsilon^2\rceil$ (total dimension $d = wL = O(\varepsilon^{-2}\log(N/\delta))$) and the median-of-estimates $\widehat{K}$, with probability at least $1-\delta$, $|\widehat{K}(G_i,G_j) - K(G_i,G_j)| \le \varepsilon \lVert c(G_i)\rVert\,\lVert c(G_j)\rVert$ for all $i,j$.
\end{theorem}

\smallskip
\noindent\textit{Proof.}
A single width-$w$ sketch is unbiased (Lemma~\ref{lem:iso}) with variance $\le \frac1w(\lVert c_i\rVert^2\lVert c_j\rVert^2 + K_{ij}^2) \le \frac2w \lVert c_i\rVert^2\lVert c_j\rVert^2$ (the sketch-variance bound and Cauchy--Schwarz). Chebyshev gives per-pair failure probability $\le 2/(w\varepsilon^2) \le 1/6$ for $w \ge 12/\varepsilon^2$. The median of $L$ independent estimates fails only if $\ge L/2$ of them do. A Chernoff bound gives $\le e^{-L/8} \le \delta/N^2$ for $L \ge 8\ln(2N^2/\delta)$. A union bound over the $\le N^2$ pairs completes the proof. \hfill $\square$

\smallskip
\noindent\emph{Remark (single-seed deployment).} The deployed encoder uses a single fixed seed ($L=1$). The sketch-variance bound is then the operative per-pair guarantee. We do \emph{not} invoke a single-sketch tail bound under a bounded coordinate-mass ratio $\lVert c(G)\rVert_\infty/\lVert c(G)\rVert_2$, since a hub-heavy graph or a coarse $N_{bin}$ can concentrate mass. The deployment relies only on unbiasedness and the $1/d$ variance.

\paragraph{Proof of Corollary~\ref{cor:lift} (Separation lift).}
For a separating pair $(G,G')$ of Theorem~\ref{thm:quant}, $c_\mu(G) = c_\mu(G')$ while $c_E(G) \neq c_E(G')$. Since $S$ is a fixed linear map, $S c_\mu(G) = S c_\mu(G')$ deterministically (identical sketches on the equated side). On the separating side, the two sketches coincide, $\tilde\phi_E(G) = \tilde\phi_E(G')$, exactly when the token-count difference $c_E(G) - c_E(G')$ lies in the null space $\ker S = \{x : Sx = 0\}$ of the sketch. That is, when $S$ collapses this nonzero difference to zero (a sketch collision). By Lemma~\ref{lem:iso} and the sketch-variance bound, $\mathbb{E}\lVert S(c_E(G){-}c_E(G'))\rVert^2 = \Delta := \lVert c_E(G) - c_E(G')\rVert^2 > 0$ with variance $\le 2\Delta^2/d$, so a collision has small probability over the seed but is not guaranteed for one fixed seed. Hence each token-level separation of Theorem~\ref{thm:quant} is preserved in the deployed embedding with high probability over the seed. \hfill $\square$

\section{Computational Bottleneck Ablation}
\label{app:rq3_phases}

To understand where E-WL spends its time on real-world graphs, we decompose each of the 137 Network Repository runs into five phases (cf.\ Sec.\ref{sec:complexity}): label mapping (P1), mass aggregation (P2), threshold retrieval (P3), normalization and quantization (P4), and label building (P5).

\begin{figure}[t]
    \centering
    \includegraphics[width=0.85\columnwidth]{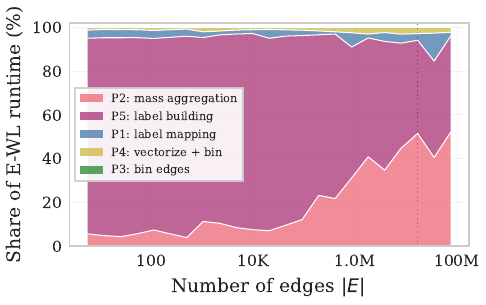}
    \caption{E-WL phase breakdown on Network Repository graphs. Phase~5 (label building) dominates on small graphs; Phase~2 (mass aggregation) becomes the bottleneck above ${\sim}5$M edges.}
    \label{fig:realworld_phases}
\end{figure}

Figure~\ref{fig:realworld_phases} plots the share of E-WL runtime consumed by each phase as a function of $|E|$, using binned medians across all graphs.
On small graphs ($|E| < 10$K), Phase~5 (string concatenation and MD5 hashing) dominates at 80--90\% of runtime, while Phase~2 (sparse COO mass aggregation) accounts for under 15\%.
As graphs grow, this balance shifts: on the largest graphs ($|E| > 10$M), Phase~2 consumes 45--63\% of runtime and Phase~5 drops to 33--44\%.
The crossover occurs around $|E| \approx 5$M.

This shift has a practical implication: Phase~5 is embarrassingly parallel (each node's label depends only on its own neighborhood), and our adaptive worker allocation exploits this effectively on medium graphs.
However, for the largest graphs, further optimization of Phase~2 (the sparse matrix construction) would yield the greatest benefit.
Phases P1, P3, and P4 remain negligible ($< 5$\% combined) at all scales.

\section{System Optimizations}
\label{sec:system_optim}

Sec.~\ref{sec:complexity} described four engineering optimizations that enable E-WL to scale: CSR + sparse COO aggregation, parallel label hashing, disk-backed corpus, and threshold caching.
We now quantify their individual contributions on controlled synthetic graphs, isolating each optimization's effect on runtime and memory.

All experiments use Barab\'{a}si--Albert graphs ($m{=}50$, edge probabilities $\sim \mathcal{U}(0.1, 0.9)$) with $T{=}3$ WL iterations and $N_{bin}{=}8$ bins.
Edge counts range from 48K to 1M.
Each configuration runs in an isolated subprocess so that peak resident set size (RSS) reflects a single variant.
We report mean $\pm$ std over 3 repetitions.

\subsection{CSR + Sparse Mass Aggregation}
\label{sec:optim_sparse}

Phase~2 aggregates probability-weighted neighbor masses into a node-by-label matrix.
A dense implementation built on top of NetworkX dict-of-dict adjacency allocates a full $|V| \times |\mathcal{L}|$ array (where $\mathcal{L}$ is the number of unique labels). Since $|\mathcal{L}| \approx |V|$ on these graphs, this is quadratic in both time and space.
Our optimized path replaces both layers jointly: the input graph is held in CSR (row pointers, column indices, edge probabilities), and Phase~2 builds the mass matrix as a COO sparse matrix from non-zero entries only, reducing complexity to $O(|E|)$.
The numbers below therefore measure the combined effect of switching from a NetworkX dict-of-dicts + dense $|V|\times|\mathcal{L}|$ matrix to a CSR adjacency + COO mass matrix.

\begin{figure}[tb!]
    \centering
    \includegraphics[width=\columnwidth]{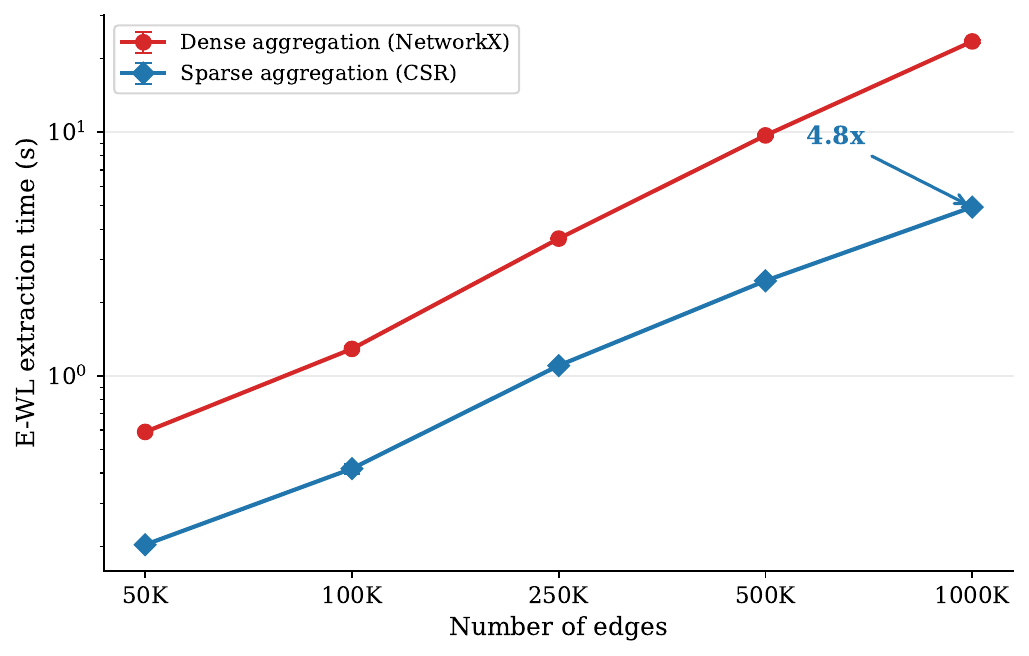}
    \caption{E-WL extraction time vs.\ edge count. The CSR + sparse COO stack provides a $4.8\times$ speedup over the NetworkX + dense baseline at ${\sim}1$M edges.}
    \label{fig:ewl_time}
\end{figure}

\textbf{Runtime} (Figure~\ref{fig:ewl_time}).
At ${\sim}1$M edges, the NetworkX + dense baseline requires 23.6\,s while the CSR + COO path completes in 4.9\,s, a $4.8\times$ speedup.
The gap widens with graph size because the dense path's quadratic cost grows faster than the CSR + COO path's $O(|E|)$ cost.

\begin{figure}[tb!]
    \centering
    \includegraphics[width=\columnwidth]{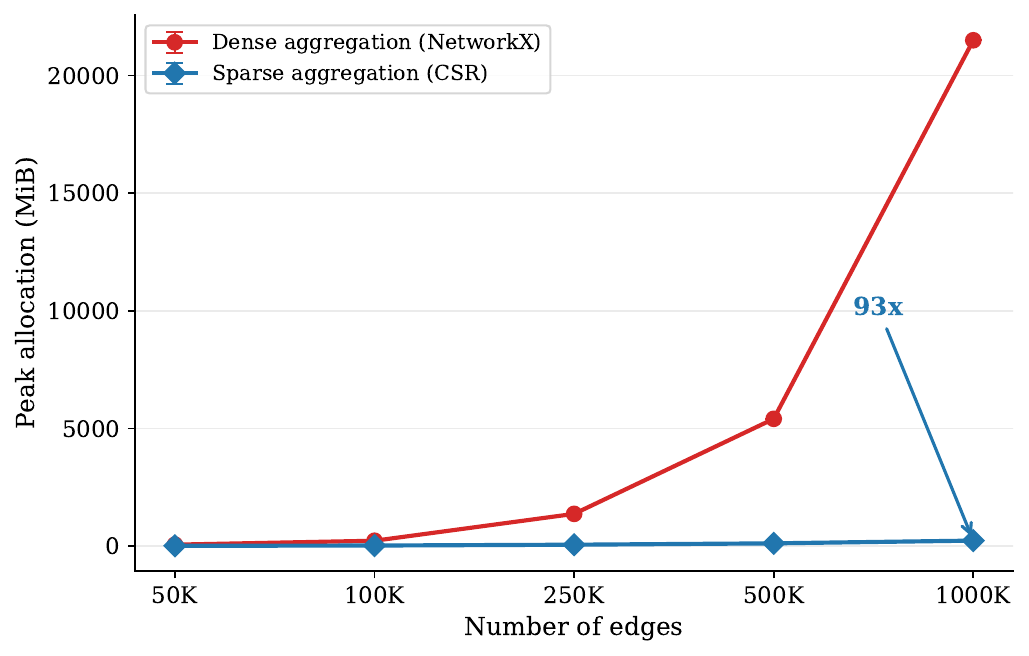}
    \caption{Peak RSS vs.\ edge count. The NetworkX + dense path grows quadratically (21\,GiB at ${\sim}$1M edges); the CSR + sparse COO stack stays under 700\,MiB, a 93$\times$ reduction.}
    \label{fig:ewl_memory}
\end{figure}

\textbf{Memory} (Figure~\ref{fig:ewl_memory}).
At ${\sim}1$M edges ($|V|{=}20{,}000$), the NetworkX + dense baseline consumes 21.2\,GiB of peak RSS, while the CSR + COO path requires only 232\,MiB, a $\mathbf{93\times}$ reduction.
The dense path's quadratic memory growth makes it infeasible beyond moderate graph sizes. The CSR + COO path remains practical through the entire range tested.

\begin{figure}[tb!]
    \centering
    \includegraphics[width=0.85\columnwidth]{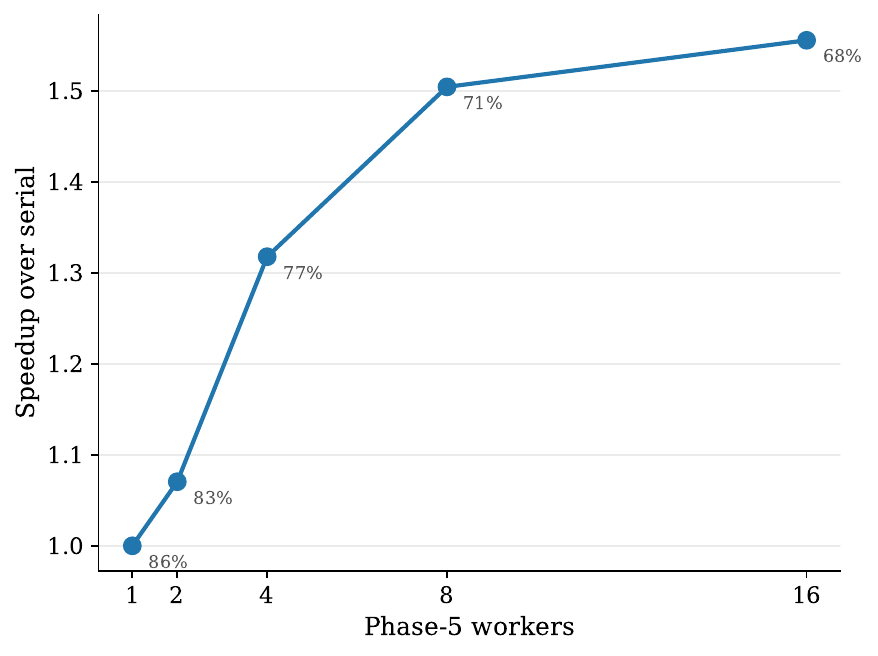}
    \caption{Label-hashing parallel scaling ($|V|{=}20{,}000$, $m{=}10$). 16 workers yield a $1.6\times$ speedup over serial. The percentages under the data points note \% of time occupied by Phase 5.}
    \label{fig:phase5_scaling}
\end{figure}
\subsection{Parallel Label Building}
\label{sec:optim_parallel}

Phase~5's string concatenation and MD5 hashing of sorted neighbor features is embarrassingly parallel: each node's label depends only on its own neighborhood.
We distribute this phase across CPU cores using fork-based multiprocessing with copy-on-write shared memory for the read-only sparse arrays.

Figure~\ref{fig:phase5_scaling} shows the effect on a BA graph with $|V|{=}20{,}000$ ($T{=}2$, $N_{bin}{=}16$).
Increasing from 1 to 16 workers reduces total E-WL time from 2.62\,s to 1.62\,s, a $1.6\times$ speedup.
Phase~5 accounts for 86\% of serial runtime at this scale, so the end-to-end gain is bounded by the serial fraction (Phase~2 aggregation).
Returns diminish beyond 8 workers due to fork and IPC overhead.
On larger graphs where Phase~2 becomes the bottleneck (cf.\ Sec. \ref{app:rq3_phases}), further gains require optimizing the sparse matrix construction itself.

\end{document}